\documentclass[journal]{IEEEtran}
\usepackage[T1]{fontenc}
\usepackage{amsmath,amssymb,amsthm,bm,graphicx,booktabs}
\usepackage{flushend}
\usepackage[dvipsnames]{xcolor}
\usepackage{colortbl}
\definecolor{oursmint}{HTML}{E2F1EA}
\definecolor{losssalmon}{HTML}{F9E8E4}
\usepackage{ragged2e}
\usepackage{tikz}
\usetikzlibrary{arrows.meta}
\definecolor{taskblue}{HTML}{0D47A1}
\definecolor{taskred}{HTML}{BF360C}
\definecolor{taskgreen}{HTML}{2E7D32}
\DeclareRobustCommand{\SceneOn}{\textnormal{\textsc{Scene-Aware}}}
\DeclareRobustCommand{\SceneOff}{\textnormal{\textsc{Scene-Disabled}}}
\DeclareRobustCommand{\Full}{\textnormal{\textsc{Full}}}
\DeclareRobustCommand{\RouteOnly}{\textnormal{\textsc{Route-Only}}}
\DeclareRobustCommand{\Reduced}{\textnormal{\textsc{Reduced}}}
\newcommand{\legendline}[2]{\textcolor{#1}{\rule[.35ex]{1.5em}{.7pt}}\ #2}
\newcommand{\legenddash}[2]{\textcolor{#1}{\rule[.35ex]{.4em}{.7pt}\kern.15em\rule[.35ex]{.4em}{.7pt}\kern.15em\rule[.35ex]{.4em}{.7pt}}\ #2}
\makeatletter
\newenvironment{titlefigure}{\begin{minipage}{\textwidth}\def\@captype{figure}\centering}{\end{minipage}}
\makeatother

\usepackage[colorlinks=true,linkcolor=taskblue,citecolor=taskblue,urlcolor=taskblue]{hyperref}
\usepackage[capitalize,nameinlink]{cleveref}
\Crefname{figure}{Fig.}{Figs.}
\Crefname{table}{Table}{Tables}
\Crefname{section}{Section}{Sections}
\Crefname{appendix}{Appendix}{Appendices}
\Crefname{assumption}{Assumption}{Assumptions}
\Crefname{proposition}{Proposition}{Propositions}
\Crefname{theorem}{Theorem}{Theorems}
\Crefname{corollary}{Corollary}{Corollaries}
\Crefname{example}{Example}{Examples}
\Crefname{equation}{}{}
\Crefformat{equation}{(#2#1#3)}
\Crefrangeformat{equation}{(#3#1#4)--(#5#2#6)}
\newtheorem{assumption}{Assumption}
\newtheorem{proposition}{Proposition}
\newtheorem{theorem}{Theorem}
\newtheorem{corollary}{Corollary}
\newtheorem{example}{Example}
\hypersetup{pdftitle={Task-State Energy Fields for Safe Reactive Control under Contact Constraints: Theory and Application to Bimanual Robotic Manipulation},pdfauthor={Clinton Enwerem, John S. Baras, Calin Belta}}
\newcommand{\R}{\mathbb{R}}
\newcommand{\dd}{\mathrm{d}}
\title{Task-State Energy Fields for Safe Reactive Control\protect\\under Contact Constraints: Theory and Application\protect\\to Bimanual Robotic Manipulation}
\author{Clinton Enwerem\textsuperscript{1}, John S. Baras\textsuperscript{1}, and Calin Belta\textsuperscript{1}\thanks{\textsuperscript{1}The authors are with the Department of Electrical and Computer Engineering and the Institute for Systems Research (ISR), University of Maryland, College Park, MD, USA. Emails:~\texttt{\char`\{enwerem, baras, calin\char`\}@umd.edu}.}
}
\IEEEaftertitletext{\begin{titlefigure}
\resizebox{\linewidth}{!}{\begin{tikzpicture}[x=1cm,y=1cm,font=\sffamily\scriptsize,>=Stealth]
\path[use as bounding box] (0,-.38) rectangle (17.6,3.90);
\foreach \x/\name/\heading in {0/carry/{(a) Transfer, 8.93 s},6/insert/{(b) Insert, 16.50 s},12/withdraw/{(c) Withdraw, 20.86 s}} {
  \node[anchor=north west,inner sep=0pt] at (\x,3.50)
    {\setlength{\fboxrule}{1pt}\setlength{\fboxsep}{0pt}\fbox{\includegraphics[width=5.6cm,trim=0 45 256 35,clip]{figures/teaser_frames/\name.png}}};
  \node[anchor=south,font=\sffamily\small\bfseries,text=taskblue] at (\x+2.8,3.60) {\heading};
}
\begin{scope}[x=5.6cm,y=3.50cm]
\node[anchor=west,fill=white,fill opacity=.92,text opacity=1,inner sep=1.4pt,font=\sffamily\tiny] (human) at (.26,.87) {Human left hand};
\draw[white,line width=1.7pt] (human.south)--(.325,.520);
\draw[taskred,line width=.7pt] (human.south)--(.325,.520);
\node[anchor=west,fill=white,fill opacity=.92,text opacity=1,inner sep=1.4pt,font=\sffamily\tiny] (right) at (.58,.87) {Robot right hand};
\draw[white,line width=1.7pt] (right.south west)--(.500,.295);
\draw[taskblue,line width=.7pt] (right.south west)--(.500,.295);
\node[anchor=east,fill=white,fill opacity=.92,text opacity=1,inner sep=1.4pt,font=\sffamily\tiny] (left) at (.985,.68) {Robot left hand};
\draw[white,line width=1.7pt] (left.south west)--(.645,.345);
\draw[taskblue,line width=.7pt] (left.south west)--(.645,.345);
\end{scope}
\node[anchor=north,align=center] at (2.8,-.10) {Adapt the part path with grasp retained};
\node[anchor=north,align=center] at (8.8,-.10) {Maintain alignment and housing support};
\node[anchor=north,align=center] at (14.8,-.10) {Withdraw once support and release are confirmed};
\end{tikzpicture}
}
\caption{\textbf{Manipulation Constraints Change with Contact Mode.} Bimanual assembly in simulation. (a) The robot supports the yellow housing with its left hand while grasping and relocating the blue key-like part with its right hand. (b) Insertion requires alignment, grasp retention, and housing support, leaving arm redundancy and timing available for scene response. (c) Seating, support, and release conditions must be satisfied before withdrawal. The task-state field limits tracking error and kinetic energy during the response to human motion.}
\label{fig:teaser}
\end{titlefigure}\par\vspace{.6\baselineskip}
}
\begin{document}
\maketitle

\begin{abstract}
Reactive manipulation requires motion responses that preserve physical contacts for grasping, supporting, and positioning objects while avoiding moving obstacles. Existing safety filters and energy-based governors either penalize every joint deviation from a nominal posture or decouple arm avoidance from the kinetic energy of the robot--object system. This paper formulates a task-state energy field combining object-pose error, hand-posture error, and total robot--object kinetic energy inside a contact-mode-aware explicit reference governor and one-step predictive torque filter. Excluding arm-joint reference error frees redundant null-space motion to clear obstacles while preserving sublevel bounds on object pose, hand closure, joint velocity, and one-step screened actuator torques. Discrete-time analysis and a continuous-time zero-order-hold corollary establish exact mechanical energy dissipation of the inner implicit impedance law, multi-step inductive sublevel invariance with a finite-time progress-versus-hold dichotomy, and explicit clearance bounds under observation lag and noise. In 500\,Hz Isaac Lab PhysX bimanual assembly trials against a 24-segment SOMA-X human collider, the proposed \Full{} controller completes all four human motion trajectories with zero physical contact (59.97\,mm and 58.06\,mm separation on standard and fast reaches), whereas \textsc{SSM}, \textsc{Joint-ERG}, \textsc{APF}, and \textsc{CBF-QP} achieve at most one completion. Across a twelve-run placement--onset grid, scene conditioning maintains zero contact everywhere (nine full-margin completions, one reduced-clearance completion, and two conservative zero-contact halts). Perturbation, ablation, and budget studies confirm full-margin completion under up to 80\,ms observation delay, 10\,mm segment noise, and \(0.90\times\) object inertia, and establish a two-sided energy window bounded by lift dynamics and insertion grasp retention.
\end{abstract}


\section{Introduction}\label{sec:introduction}
Obstacle avoidance during manipulation is constrained by the physical relationships that make the task possible. Consider the task of bimanual assembly (\Cref{fig:teaser}). To successfully achieve this task, the robot must transport the part, retaining its grasp while supporting the housing in anticipation of the additional load contributed by the part. Insertion must also retain alignment. An avoidance command can increase obstacle separation while inadvertently disrupting any of these relationships, so the control problem is to adapt motion and timing using the degrees of freedom available in the current contact mode (\Cref{fig:teaser}).

Available degrees of freedom change as contacts are established and released. During transport, the object and grasping end-effector can move together along a modified path. During insertion, alignment restricts end-effector motion, but arm redundancy may still permit posture changes. After seating and release, the end-effector can withdraw. Changing execution timing provides another response when spatial motion is constrained. A useful criterion must limit manipulation error and motion without unnecessarily excluding these responses.

We define a task-state energy field from manipulated-object pose error, hand-posture error, and full robot--object kinetic energy. Arm-joint reference error is excluded: a redundant posture change need not alter either the object pose or hand closure. Arm motion still contributes kinetic energy, and any induced object or hand error remains penalized. This budget distinguishes deviation from a nominal arm configuration from degradation of the quantities needed for manipulation.

As a common criterion, the field constrains reference adaptation, phase regulation, and predicted torque response. Spatial searches adjust object paths and redundant arm postures; a phase regulator changes progress using observed obstacle motion. Contact-force allocation and admittance convert the selected targets into joint equilibria, and an implicit-impedance controller computes actuator torques. A one-step contact-dynamics prediction then evaluates the field value under each proposed torque. Grasp, support, seating, and release conditions govern transitions independently of these reference and input screens.

Our contribution is this contact-mode-aware explicit reference governor and one-step predictive torque filter unified around the task-state energy criterion during a prescribed contact sequence. It differs from a grasp distance field, which quantifies configuration-space distance to a grasp set~\cite{enwerem2026gdf}. It also differs from energy-based explicit reference governors~\cite{garone2016explicit,gautam2026cerg}: the budget retains object and hand errors and full kinetic energy while allowing arm-configuration deviation. Contact and impedance control realize the adapted motion; the field determines which candidate references and predicted actuator responses fit the budget.

We evaluate this control architecture in bimanual assembly, where the robot supports a housing with its left hand while grasping, relocating, and inserting a key-like part with its right hand under nearby human motion. Rigid-body contact dynamics execute at 500\,Hz in Isaac Lab~\cite{mittal2025isaaclab} against four kinematic SOMA-X human motion trajectories~\cite{saito2026soma} backed by PhysX convex-hull colliders. Under four explicit assumptions, four propositions, two theorems, and one corollary establish redundancy invariance, coordinate bounds on sublevel sets, corridor and phase-rate boundedness, discrete-time energy dissipation of the implicit impedance law, inductive multi-step sublevel invariance with a finite-time hold-versus-progress dichotomy, inter-sample continuous-time invariance under zero-order hold, and sensing-margin bounds under observation lag and noise. A 64-run simulation study quantifies scene-conditioned adaptation, isolates each spatial, posture, phase, and torque-screening mechanism, tests the excluded arm-reference penalty and online timing selector in controlled pairs, benchmarks \Full{} against \textsc{SSM}, \textsc{APF}, \textsc{CBF-QP}, and \textsc{Joint-ERG} across four human reaches and a twelve-cell placement--onset grid, and evaluates robustness across observation delay, pose noise, unmodeled contact friction and mass, outer command rate, and conservative contact-force allocation.

\section{Related Work}\label{sec:related-work}
\subsection{Fields for Motion and Grasp Execution}\label{sec:related-grasp}
Artificial potential fields generate reactive obstacle-avoidance commands~\cite{khatib1986avoidance}, and navigation functions combine goal attraction with obstacle geometry to guarantee convergence under their construction assumptions~\cite{rimon1992navigation}. Learned stable dynamical systems fit smooth motion-generating vector fields to demonstrations while imposing attractor stability~\cite{khansari2011seds}. Configuration-space distance fields extend signed distance representations directly into joint space, providing unit-norm gradients for collision-free inverse kinematics and reactive motion generation~\cite{li2024cdf}.

Grasping formulations separate hand-posture synthesis from geometric and wrench-space quality guarantees~\cite{rimon2019mechanics,roa2015grasp}. Low-dimensional eigengrasp subspaces enable rapid interactive pre-grasp search across articulated hands~\cite{ciocarlie2009hand}. Differentiable min-weight metrics accelerate force-closure optimization~\cite{li2023frogger}, while analytic robustness bounds quantify sensitivity to friction and surface-normal uncertainty prior to execution~\cite{li2024intrinsic,enwerem2026firmgrasp}. Generative \(\mathrm{SE}(3)\)-equivariant flows further synthesize contact-grounded dexterous grasps~\cite{enwerem2026equidexflow}, and configuration-space grasp distance fields encode smooth distances to finite arm--hand grasp sets with barrier-filtered gradient feedback~\cite{enwerem2026gdf}. In contrast to gradient-following distance fields or static grasp metrics, the task-state field evaluates manipulation error and full robot--object kinetic energy relative to an evolving reference. Bounded spatial and phase searches select the closed-loop response, while grasp retention is verified directly from physical contact evidence.

\subsection{Task Redundancy and Energy-Based Contact Control}\label{sec:related-energy}
Hybrid position/force control regulates motion and contact wrench along complementary task directions~\cite{raibert1981hybrid}. Operational-space formulations decouple Cartesian task execution from null-space posture control~\cite{khatib1987operational}, and whole-body hierarchies extend this separation across prioritized contacts~\cite{sentis2005synthesis}. Redundant manipulators exploit arm null-space freedom for dynamic obstacle avoidance~\cite{maciejewski1985obstacle}, a mechanism refined by depth-space repulsion~\cite{flacco2012depth}. The task-state field adopts the same task-versus-posture distinction: arm-configuration deviation incurs zero energy penalty, whereas object error, hand-posture error, and full robot--object kinetic energy remain strictly bounded.

Energy shaping provides complementary tools for safe physical interaction. Impedance control prescribes target dynamic compliance~\cite{hogan1985impedance}, and interconnection and damping assignment constructs closed-loop storage functions for passivity-based stabilization~\cite{ortega2002ida}. Object-level impedance laws regulate manipulation wrenches directly at the grasped-object frame~\cite{pfanne2020object}, and adaptive finger coordination preserves grasp stability under unmodeled disturbances~\cite{khadivar2023adaptive}. Energy tanks track exchanged energy under variable stiffness~\cite{ferraguti2013tank,kronander2016stability}, enabling safety-aware hierarchical compliance control~\cite{michel2022compliance} and energy-consistent sampled-data interconnections~\cite{stramigioli2005sampled}. Bimanual interaction control similarly combines force allocation, equilibrium adaptation, and retargeting~\cite{wen2023bimanual}. Unlike passivity-based storage functions, the task-state energy field serves as an operational budget across the manipulation schedule: an implicit impedance law computes nominal torques, and a discrete contact prediction screens the resulting field value.

\subsection{Reference Governors and Predictive Input Filters}\label{sec:related-safety}
Reference governors enforce state and input constraints around an existing closed-loop controller~\cite{garone2017governors}. Discrete-time governors attenuate reference steps using output-admissible sets~\cite{gilbert1995governor}, nonlinear predictive governors condition admissibility on dynamic rollouts~\cite{bemporad1998governor}, and explicit reference governors regulate reference rate via Lyapunov-level safety margins~\cite{garone2016explicit,merckaert2022coexistence}. The compliant explicit reference governor (\textsc{CERG}) extends this paradigm into physical contact by combining joint-space and end-effector potentials under a dynamic safety margin~\cite{gautam2026cerg}. By contrast, the task-state governor differs in both its metric and its contact coupling: manipulated-object error, hand closure error, and full robot--object kinetic energy share a single budget, leaving arm null-space motion unpenalized while an inner impedance servo retains local compliance.

Optimization-based input filters act directly on candidate control commands. Control barrier functions (\textsc{CBFs}) filter nominal torques or velocities through pointwise quadratic programs to enforce forward invariance of safe sets~\cite{ames2017cbf,ames2019cbf}, extending to task-consistent manipulator hierarchies~\cite{morton2025osc}, dynamic obstacle avoidance in food preparation~\cite{singletary2022food}, and globally smooth 3D Poisson safety functions for full-body manipulator protection~\cite{wilkinson2026fullbody}. Compositional and nonsmooth barrier constructions accommodate Boolean constraint logic~\cite{molnar2023composing} and noisy multiagent inputs~\cite{enwerem2024safe}, while second-order sampled-data and tactile adaptive barrier filters regulate fingertip forces to prevent slip and over-extension~\cite{shawcortez2021cbf,kim2025robust}. Under strict actuation bounds and model uncertainty, backup-set barrier filters certify safety via online rollouts~\cite{wabersich2021filter}, switching among multiple backup strategies through learned intent classifiers~\cite{janwani2024backup} or bounding disturbed flows with expanding invariant tubes~\cite{vanwijk2025disturbance}, alongside reachability-based learning wrappers~\cite{fisac2019general}. Here, one-step contact predictions screen bounded candidate torques directly against the task-state budget, linking reference adaptation to actuator safety without solving a barrier program or assuming an infinite-horizon backup set.

\subsection{Contact-Aware Planning and Adaptive Task Phase}\label{sec:related-phase}
Whole-body model predictive control couples robot and object dynamics with mode-dependent contact constraints~\cite{sleiman2021unified}, while multicontact planners optimize discrete contact schedules alongside continuous whole-body trajectories~\cite{sleiman2023versatile}. Adaptive task timing also appears in demonstration-guided reinforcement learning, where learned residuals accelerate, slow, or reverse phase progression during disturbance recovery~\cite{sleiman2025guided}. Complementary learning methods shape safety via risk-sensitive quantile iteration~\cite{enwerem2025safety} and belief-informed hybrid switching~\cite{enwerem2026beliefhybrid}, although empirical comparisons across execution speeds show that standard imitation policies struggle to preserve temporal robustness~\cite{enwerem2026temporal}. The present controller keeps a prescribed contact schedule and its physical transition gates, ranking a finite set of forward phase rates from causal scene forecasts inside shared energy and reference bounds.

\subsection{Human Models and Deployment Conditions}\label{sec:related-human}
Human motion near the robot is one scenario requiring the manipulation responses described above. Safe human--robot interaction combines control, planning, and motion prediction~\cite{lasota2017survey}; Human-Robot Gym introduced articulated kinematic assets for benchmarking collaborative policies~\cite{thumm2024gym}, while GPU-accelerated simulators such as Isaac Lab~\cite{mittal2025isaaclab} and unified parametric body models such as SOMA~\cite{saito2026soma} enable high-rate closed-loop physics with anatomical contact geometry. Physical separation monitoring additionally depends on observation uncertainty, response time, and stopping behavior~\cite{marvel2017ssm}. Depth-based proximity barrier control~\cite{maithania2026proactive} and whole-body barrier control accounting for tracking disturbances and contact stability~\cite{lee2026safewbc} address aspects of these deployment conditions. Our evaluation uses a declared geometric margin and active PhysX human collision shapes in simulation.

\section{Problem Formulation}\label{sec:problem-formulation}
\subsection{State, Modes, and Task Completion}\label{sec:state-modes-and-task-completion}
Let \(z\in\R^{n_z}\) denote the actuated (non-mimic) generalized joint coordinates and \(q\in\R^{n_q}\) all physical joint coordinates. Fixed affine coupling gives \(q=q_0+S_qz\), where \(S_q\in\R^{n_q\times n_z}\) has full column rank. Let \(v_z\) be their velocities. For object \(i\), let \(X_i\in SE(3)\) and \(V_i\in\R^6\) denote world pose and spatial velocity in declared conventions. We write the state as
\begin{equation}
 x=(z,v_z,\{X_i,V_i\},X_{\rm ext},V_{\rm ext},c),
 \label{eq:state}
\end{equation}
where \(X_{\rm ext},V_{\rm ext}\) collect the poses and velocities of observed external bodies, and \(c\) contains contact evidence. Contact evidence and external-body observations are timestamped. Simulations use the represented bodies' ground-truth states.

A discrete mode \(m\) identifies the active contact relationships and task constraints. Phase \(s\in[0,1]\) parametrizes the complete task reference, with a specified interval for each mode. Transition to mode \(m'\) requires the physical gate \(G_{m\rightarrow m'}\) to hold for its qualification interval. Completion indicator \(C\) equals one only after all task gates, final support and release conditions, and the final dwell qualify before the trial deadline.

We refer to the controller supplying the nominal sequence, references, contact feedback, and transition gates as the \emph{task controller}. Its gates test contact retention, support, alignment, and load limits using timestamped physical observations. Missing or invalid evidence prevents a transition. In assembly, these predicates establish grasp retention, housing support, part--housing alignment, seating, and release; reference tracking alone cannot establish completion.

\subsection{Reference-Level Control Problem}\label{sec:reference-problem}
Let \(r_m(s)\) collect the nominal object poses, end-effector poses, and joint targets in mode \(m\). Contact feedback and these targets determine a joint-position equilibrium \(\bar z\), from which the inner controller computes actuator inputs. An outer filter modifies the targets and phase rate within mode-dependent candidate families. These families permit coordinated motion of a grasped object and its end-effector, redundant posture changes at fixed end-effector pose, or withdrawal after release.

We select a reference and forward phase rate from the current state and past external-body observations. Each selection must satisfy the task-state field budget and geometric clearance constraints, while the task controller retains its physical transition gates. Finite searches and sampled forecasts determine the commands; the resulting contact states and completed dwell determine task completion.

\subsection{Scene Separation and Observations}\label{sec:scene-separation-and-observations}
Let \(\mathcal P_m\) be the prohibited geometry pairs in mode \(m\). For pair \(j\), define surface clearance \(d_j(x,t)\) and
\begin{equation}
 h_j(x,t)=d_j(x,t)-d_{\mathrm{safe},j}(x,t).
 \label{eq:barrier}
\end{equation}
Here \(d_{\mathrm{safe},j}\) is the required pairwise margin. Represented geometries include robot links and hands, manipulated objects, and external bodies. Grasp, support, and mating pairs are permitted only in their assigned contact modes; the separation constraints apply to all prohibited pairs, including when the closest pair changes.

Observations retain their acquisition times. A physical separation margin must account for uncertainty, relative motion, response time, and stopping behavior; missing, delayed, or occluded geometry cannot establish clearance.

\subsection{Task and Scene Evaluation}\label{sec:task-and-scene-evaluation}
Task completion and scene separation assess different outcomes. For the state sequence \(x_k\) and mode \(m_k\) sampled at \(\Delta=2\) ms, with \(t_k=k\Delta\) and trial endpoint \(K\Delta\), we combine them in the full-task indicator
\begin{equation}
 S_{\Delta}=\mathbf{1}\{C=1\}\prod_{k=0}^{K}\mathbf{1}\!\left\{\min_{j\in\mathcal P_{m_k}}h_j(x_k,t_k)\geq0\right\}.
 \label{eq:full-task}
\end{equation}
Thus \(S_{\Delta}=1\) requires both physical completion and clearance at every sampled state. We also report completion and separation violations individually to distinguish task failure from inadequate clearance.

\section{Task-State Energy and Reactive Control}\label{sec:controller}
\subsection{Task-State Energy Field}\label{sec:task-field}
A field intended to constrain manipulation error should distinguish object tracking from redundant arm motion. We therefore combine the task controller's object and hand references with full robot--object kinetic energy, defining the nonnegative scalar field
\begin{equation}
 \begin{aligned}
 E_m(x,s,\delta)={}&T_{\rm full}(x)+\Phi_m(\{X_i\};s,\delta)\\
 &+\frac12\sum_{j\in\mathcal H} k_j(z_j-z_j^\star(s))^2,
 \end{aligned}
 \label{eq:task-field}
\end{equation}
where \(\mathcal H\) indexes actuated hand joints, \(k_j\) are hand-posture weights, and \(z_j^\star(s)\) are their references. Here \(T_{\rm full}\) is multibody kinetic energy, including all robot and manipulated-object motion. Pose potential \(\Phi_m\) quantifies manipulated-object error relative to references parametrized by phase \(s\) and spatial adaptation \(\delta\). Each mode specifies its references, permitted adaptations, and transition gates; the assembly potential in \Cref{sec:testbed} uses three body-fixed points per object to estimate part and housing pose errors.

For a budget \(E_{\max}>0\), the sublevel set \(\mathcal B_m(s,\delta)=\{x:E_m(x,s,\delta)\le E_{\max}\}\) bounds combined kinetic energy and task-reference error. Two stationary arm postures with the same object poses and hand closure can have the same field value, even if their deviations from the nominal arm reference differ. Arm motion still incurs kinetic energy. Because the inner impedance controller retains joint-equilibrium tracking, excluding arm-reference error from the field changes the acceptance criterion without removing arm control.

Reference adaptation changes the field itself: changing \(s\) or \(\delta\) can change \(E_m\) at a fixed physical state. We therefore test a candidate reference at the observed state and test its torque response at the predicted next state. Obstacle clearance and contact feasibility remain separate verification stages. External-body motion determines which spatial and phase changes are useful, the field limits their error and kinetic energy, and physical gates determine when progress is permitted.

\begin{figure*}[t]
\centering
\includegraphics[width=.99\linewidth]{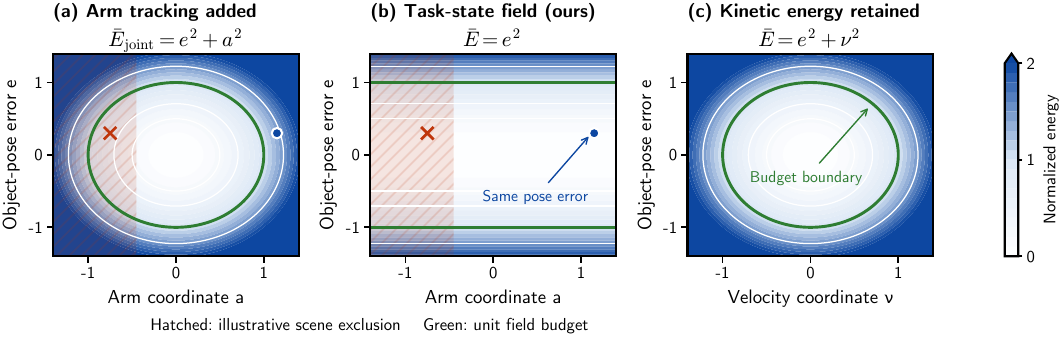}
\caption{\textbf{Task-State Energy and Arm Redundancy.} Dimensionless slices at fixed mode, phase, and hand posture. Normalized coordinates \(e,a,\nu\) denote object-pose error, redundant arm posture, and velocity; \(\bar E\) denotes energy divided by its budget. (a) Adding the arm-reference penalty in \(\bar E_{\rm joint}=e^2+a^2\) restricts posture. (b) With zero arm-reference weight and velocity, \(\bar E=e^2\) assigns the same value to the two marked postures. Scene geometry excludes the left posture; the right posture satisfies (b)'s budget but not (a)'s. (c) Kinetic energy in \(\bar E=e^2+\nu^2\) limits combinations of tracking error and motion. Green contours indicate the unit budget.}
\label{fig:field-concept}
\end{figure*}

\Cref{fig:field-concept} shows the resulting freedom at fixed mode and phase. Removing the arm-reference penalty leaves redundant posture available within the field budget, while scene geometry can exclude a posture and kinetic energy can limit its rate of change.

\subsection{Object-Relative Transport Corridor}\label{sec:object-corridor}
During transport, we allow a translation \(\delta\in\R^3\) of a grasped-object target and its palm target within an explicit corridor. References for a separately supported object remain fixed. With normalized transport phase \(u\in[0,1]\), the shift is
\begin{equation}
 \begin{aligned}
 \Delta p(s)&=4u(1-u)\delta,\\
 \|\delta\|_2&\le r,\qquad
 \|\delta_k-\delta_{k-1}\|_2\le\epsilon_p.
 \end{aligned}
 \label{eq:corridor}
\end{equation}
Here \(r\) bounds the translation, \(\epsilon_p\) bounds its change per outer update, and \(\delta_k\) is the offset at update \(k\). Both transport endpoints are fixed by this envelope, and the offset is held between updates. In the case study, the observed human torso determines the initial detour direction when the nominal path enters the activation region. For each candidate, inverse kinematics (IK) computes a grasping-arm reference for the translated palm. Candidates must retain the observed opposed contacts and satisfy bounds on joint correction, per-update change, coupled joint positions, palm-pose residual, and task-state energy. A clearance preview based on observed full-body motion ranks the remaining candidates. Once the nominal path has remained clear, the filter reduces the offset only when a short dynamics rollout predicts no greater task-state energy than retaining it.

After selecting the palm target, an arm-posture search tests redundant configurations. We project null-direction proposals through IK while retaining the palm targets to 0.1 mm and 1 mrad in the case study. This separates two spatial responses: changing the grasped-object path within its corridor and changing arm posture at a fixed palm target. Hand-closure commands and contact realization remain active in both.

\subsection{Withdrawal After Qualified Release}\label{sec:released-hand-route}
Withdrawal becomes available after object support and release, when the grasping end-effector no longer has to retain its previous pose. We select its reference family from the observed scene and defer execution until the unloading gate permits motion. In the case study, selection occurs at the first unload command. Let \(d_{\rm ext}(t)\) denote minimum observed external-body clearance, \(d_{\rm ext}^+(t;h)\) its constant-twist forecast over \(h=0.1\) s, and \(e_{\rm scene}\) the scene-filter enable flag. We select
\begin{equation}
 \begin{aligned}
 d_*(t)&=\min\{d_{\rm ext}(t),d_{\rm ext}^+(t;h)\},\\
 r_{\rm release}&=\begin{cases}
 \mathrm{raised},&e_{\rm scene}=1,\ d_*<d_{\rm act},\\
 \mathrm{vertical},&\text{otherwise}.
 \end{cases}
 \end{aligned}
 \label{eq:release-route}
\end{equation}
Here \(d_{\rm act}=0.25\) m. Equation~\Cref{eq:release-route} describes \SceneOn{} and \SceneOff{}; the \RouteOnly{} ablation retains observed-scene route selection while disabling the other scene responses. Assembly-specific withdrawal targets and IK realization are given in \Cref{sec:case-references}.

\subsection{Progress Regulation and Equilibrium Admissibility}\label{sec:admission}
Phase rate and equilibrium clearance must be verified before each reference update. At every 20 ms outer cycle, the filter selects a phase rate and tests the resulting joint-position equilibrium. Before issuing an equilibrium, it tests robot-link, hand, and manipulated-object geometry against external bodies at their observed poses and at a 100 ms constant-twist forecast. During lift and transfer, it also tests future task equilibria with the selected path, posture, and current admittance offset. In the case study, 50 mm robot--external-body clearance and nonintersection between fixed-testbed and external-body geometry are required. A failed forecast screen may trigger a bounded phase hold while the inner torque controller continues at 2 ms.

Nominal phase rate decreases as task-state energy increases:
\begin{equation}
 \dot s_0=\frac{v_0/D}{1+\gamma E_m/E_{\max}},\qquad
 \dot s_{\max}=v_0/D,
 \label{eq:nominal-rate}
\end{equation}
where \(D\) is the nominal reference duration, \(v_0\) is its dimensionless speed factor, \(\gamma\) is the timing gain, and \(E_{\max}\) is the field budget defined in \Cref{sec:task-field}. We set \(v_0=3\), \(\gamma=4\), and \(E_{\max}=0.5\) J. Scene regulation selects a rate relative to this energy-dependent nominal rate; it does not replace the physical transition gates.

Scene-conditioned rate search is active during lift and transfer. During unloading and withdrawal it additionally requires observed part release, loss of opposed finger contact, table support, and low part speed. Otherwise it retains the nominal rate. We predict clearance over a 0.6 s horizon \(H\), using the candidate set \(\Lambda=\{1,1.5,2,2.5,3,3.5,4,4.5\}\). For nominal rate \(\dot s_0\), the candidate is \(\dot s_{\lambda}=\min\{\lambda\dot s_0,\dot s_{\max}\}\), with its future phase clipped to the current stage endpoint. It predicts the minimum represented separation along three future task references,
\begin{equation}
 \hat d_{\lambda}=\min_{\ell\in\{1/3,2/3,1\}}\ \min_j
 d_j\bigl(\hat x_{\lambda}(t+\ell H),t+\ell H\bigr),
 \label{eq:scene-phase-preview}
\end{equation}
where \(\hat x_{\lambda}\) combines the task controller reference at phase \(s+\dot s_{\lambda}\ell H\), clipped to the current mode endpoint, with external-body poses extrapolated from past observations. Because the preview is kinematic, it retains observed grasp attachments when opposed contact is present and extrapolates external-body motion. Candidate energy is evaluated at the current physical state with the next reference. Contact dynamics enter the separate torque screen in \Cref{sec:torque-realization}.

When \(\hat d_1\geq0.25\) m, the regulator retains the nominal rate. Otherwise it selects the largest rate whose next-command field value is at most 0.5 J and predicted clearance is at least 60 mm. If no rate achieves the required clearance, it selects the energy-admissible candidate with greatest predicted clearance, provided the improvement over nominal is at least 2 mm. If neither rule applies, the rate remains nominal. The 60 mm preview threshold adds a 10 mm buffer to the 50 mm sampled-state margin. Current geometry and the proposed equilibrium are verified after rate selection.

If a proposed equilibrium fails a forecast clearance screen, the filter may hold the last accepted equilibrium and pause phase. Current geometry is still verified at every native step. During a two-object grasp, holding requires retained opposed contacts and current clearance. After seating and release, holding requires table support, low part speed, and clearance between the retained hand equilibrium and both objects. Each hold is limited to 0.6 s. Failure of these conditions, or expiry without an acceptable equilibrium, terminates execution. Physical transition gates remain active throughout. An accepted equilibrium passes to the torque controller.

\subsection{Torque Realization and Invariance Filtering}\label{sec:torque-realization}
Selected references must be realized under the contacts grasping and supporting the objects. We allocate target forces over observed hand--object and support patches, subject to wrench balance, friction, and normal-load bounds. Force increments relative to preload, together with force-error feedback, drive a discrete admittance. Its bounded displacement modifies the position reference to produce equilibrium \(\bar z\); joint limits and mode-dependent object and scene clearances are verified on this final equilibrium.

With reduced robot mass \(M_r\), bias-minus-gravity term \(b_r\), diagonal stiffness \(K_p\), damping \(K_d\), and native period \(\Delta\), the inner controller computes
\begin{equation}
 \begin{aligned}
 \widetilde v&=(M_r+\Delta K_d+\Delta^2K_p)^{-1}\\
 &\quad\times[M_rv_z+\Delta K_p(\bar z-z)],\\
 \tau^{\rm imp}&=b_r+K_p(\bar z-z-\Delta\widetilde v)-K_d\widetilde v.
 \end{aligned}
 \label{eq:inner-impedance}
\end{equation}
Velocity \(\widetilde v\) is a free-motion implicit prediction. Because it omits contact reactions, we screen the resulting torque using a one-step prediction of the discrete contact dynamics.

For candidate actuator torque \(\tau\), let \(\widehat x^+(\tau)\) denote the predicted robot--object state and \(s^+\) the proposed next phase, clipped below the current mode endpoint. Effort bounds and
\begin{equation}
 \max_{\sigma\in\{s,s^+\}}
 E_m(\widehat x^+(\tau),\sigma,\delta)
 \le E_{\max}-\varepsilon_E,
 \label{eq:torque-field-filter}
\end{equation}
must both hold, where \(\varepsilon_E>0\) is the numerical reserve. We first test \(\tau^{\rm imp}\), then bounded blends toward a braking torque, a retained arm torque, and local arm-torque proposals if needed. Every selected torque passes the same native prediction; failure to find one terminates execution. No additional contact-force correction bypasses this screen; \Cref{app:spec} specifies the complete search and numerical settings.

\begin{figure*}[t]
\centering
\includegraphics[width=.75\textwidth]{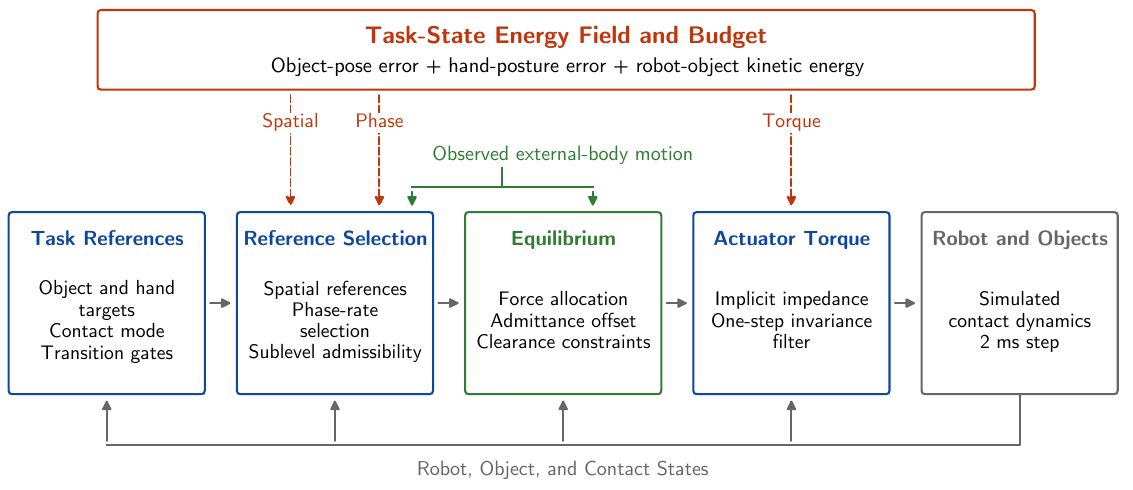}
\caption{\textbf{Shared Task-State Control Architecture.} The task-state field constrains spatial-reference changes, determines nominal phase regulation and limits scene-conditioned rate choices, and enforces one-step sublevel invariance on actuator torque. External-body observations guide reference selection and clearance constraints. Force allocation and admittance form the equilibrium, while impedance control supplies nominal torque. Contact and support conditions govern task transitions.}
\label{fig:architecture}
\end{figure*}

\Cref{fig:architecture} summarizes the control architecture. Reference and phase selection evaluate the error associated with a proposed equilibrium; the invariance filter evaluates its predicted dynamic response. Clearance constraints enforce obstacle separation, while contact evidence governs the task sequence. Force/admittance and impedance control supply the physical realization common to these decisions.

\subsection{Theoretical Analysis of the Task-State Governor and Torque Filter}\label{sec:properties}
We state four standing assumptions and establish the properties of the task-state field~\Cref{eq:task-field}, inner implicit impedance, outer reference governor, and predictive torque filter for general contact-constrained mechanical systems before specializing to the bimanual benchmark.

\begin{assumption}[Bounded Inertia and Positive-Definite Gains]\label{assump:inertia}
On the coupled joint domain \(\mathcal Z\), the reduced inertia matrix satisfies \(0\prec\lambda_{\min}(M_r)I\preceq M_r(z)\preceq\lambda_{\max}(M_r)I\), and the inner impedance matrices \(K_p,K_d\succ0\) are symmetric positive definite.
\end{assumption}

\begin{assumption}[Bounded One-Step Contact-Dynamics Mismatch]\label{assump:mismatch}
Along executed steps, the realized closed-loop state \(x_{k+1}\) differs in field value from the one-step prediction \(\widehat x^+(\tau_k)\) at most by
\(|E_m(x_{k+1},\sigma,\delta_k)-E_m(\widehat x^+(\tau_k),\sigma,\delta_k)|\le\eta_E\) for \(\sigma\in\{s_k,s_{k+1}\}\).
\end{assumption}

\begin{assumption}[Bounded Inter-Sample Energy Rate]\label{assump:intersample}
Under bounded actuator effort on \(\mathcal B_m\), continuous-time zero-order-hold (ZOH) trajectories over \(t\in[t_k,t_{k+1})\) obey \(\bigl|\frac{\dd}{\dd t}E_m(x(t),s_k,\delta_k)\bigr|\le L_E\) for finite Lipschitz constant \(L_E\ge0\).
\end{assumption}

\begin{assumption}[Bounded Observation Clearance Error]\label{assump:obs}
Delayed and noisy external-body pose observations yield a predicted separation \(\widehat d\) whose error against true surface clearance \(d\) obeys \(|\widehat d-d|\le\Delta d_{\rm obs}\) over each admission horizon.
\end{assumption}

\begin{proposition}[Redundancy Invariance and Sublevel Containment]\label{prop:redundancy}
Let \(x=(z,v_z,\{X_i,V_i\},X_{\rm ext},V_{\rm ext},c)\) and \(\tilde x=(\tilde z,v_z,\{X_i,V_i\},X_{\rm ext},V_{\rm ext},c)\) share identical velocities, object states, and hand joint coordinates \(\tilde z_{\mathcal H}=z_{\mathcal H}\), while differing only in arm joint coordinates \(\tilde z_{\mathcal A}\neq z_{\mathcal A}\) with \(T_{\rm full}(\tilde x)=T_{\rm full}(x)\), where \(\mathcal A\) denotes the arm-joint index set. For fixed \((m,s,\delta)\) with zero arm weight, \(E_m(\tilde x,s,\delta)=E_m(x,s,\delta)\). If instead an arm-reference penalty \(\frac{1}{2}\sum_{j\in\mathcal A}k_j(z_j-z_j^\star)^2\) with \(k_j>0\) is added as in~\Cref{eq:field-comparison}, every sublevel set \(\{x:E_{\rm joint}(x,s,\delta)\le E_{\max}\}\) is strictly contained in \(\mathcal B_m(s,\delta)\).
\end{proposition}
\begin{proof}
In~\Cref{eq:task-field}, \(\Phi_m\) depends only on object poses \(\{X_i\}\) and the third sum ranges strictly over hand indices \(\mathcal H\), so changing \(z_{\mathcal A}\) while keeping \(T_{\rm full}\) fixed leaves \(E_m\) unchanged. Because the added arm penalty is strictly positive whenever \(\tilde z_{\mathcal A}\neq z_{\mathcal A}^\star\), \(E_m(x,s,\delta)\le E_{\rm joint}(x,s,\delta)\) everywhere, giving strict containment of the arm-penalized sublevel set.
\end{proof}

\begin{proposition}[Task-Coordinate Bounds on Sublevel Sets]\label{prop:bounds}
Under \Cref{assump:inertia}, on \(\mathcal B_m(s,\delta)=\{x:E_m(x,s,\delta)\le E_{\max}\}\) with orthogonal anchor potential \(\Phi_m=\frac{\kappa}{6}\sum_{i\in\mathcal I}\sum_{k=1}^3\|p_i+R_i a_k-p_i^\star-R_i^\star a_k\|_2^2\) (\(a_1=0\), \(a_2=(\ell,0,0)^T\), \(a_3=(0,\ell,0)^T\), \(\ell>0\), \(\kappa>0\)) and hand weights \(k_{\min}=\min_{j\in\mathcal H}k_j>0\):
\begin{enumerate}
\item For each object \(i\in\mathcal I\) with translation error \(p_i-p_i^\star\) and relative rotation angle \(\theta_i\in[0,\pi]\),
\begin{equation}
 \|p_i-p_i^\star\|_2\le\sqrt{\frac{6E_{\max}}{\kappa}},\quad
 \sin\frac{\theta_i}{2}\le\frac{3}{\ell}\sqrt{\frac{E_{\max}}{2\kappa}}.
 \label{eq:pose-bounds}
\end{equation}
\item Hand coordinates satisfy \(\|z_{\mathcal H}-z_{\mathcal H}^\star\|_2\le\sqrt{2E_{\max}/k_{\min}}\).
\item Joint velocities satisfy \(\|v_z\|_2\le\sqrt{2E_{\max}/\lambda_{\min}(M_r)}\).
\end{enumerate}
\end{proposition}
\begin{proof}
All terms in~\Cref{eq:task-field} are nonnegative, so \(\Phi_m\le E_{\max}\). Because \(a_1=0\), the \(a_1\) summand yields \(\frac{\kappa}{6}\|p_i-p_i^\star\|_2^2\le E_{\max}\), giving the translation bound. Setting \(u=(R_i-R_i^\star)a_2\) and \(v=(R_i-R_i^\star)a_3\), let \(\Delta_k=p_i-p_i^\star+(R_i-R_i^\star)a_k\) and \(\bar\Delta=\frac{1}{3}(\Delta_1+\Delta_2+\Delta_3)\). Expanding the variance identity gives \(\sum_{k=1}^3\|\Delta_k\|_2^2=3\|\bar\Delta\|_2^2+\frac{1}{3}(\|u\|_2^2+\|v\|_2^2+\|u-v\|_2^2)\ge\frac{1}{3}(\|u\|_2^2+\|v\|_2^2)\). For relative rotation \(R_i^\star{}^T R_i\) by angle \(\theta_i\) about unit axis \(\omega\), Rodrigues' identity gives \(\|u\|_2^2+\|v\|_2^2=4\ell^2\sin^2(\theta_i/2)(1+\omega_z^2)\ge4\ell^2\sin^2(\theta_i/2)\), hence \(\frac{2}{9}\kappa\ell^2\sin^2(\theta_i/2)\le E_{\max}\), proving~\Cref{eq:pose-bounds}. Items~2 and~3 follow identically from \(\frac{1}{2}k_{\min}\|z_{\mathcal H}-z_{\mathcal H}^\star\|_2^2\le E_{\max}\) and \(\frac{1}{2}\lambda_{\min}(M_r)\|v_z\|_2^2\le T_{\rm full}\le E_{\max}\).
\end{proof}

\begin{proposition}[Bounded Phase Rate and Corridor Endpoints]\label{prop:corridor}
For every \(E_m\ge0\), \(v_0>0\), \(\gamma\ge0\), and \(\lambda\in\Lambda\), the nominal and regulated phase rates satisfy \(0<\dot s_{\min}\le\dot s_0<\dot s_{\lambda}\le\dot s_{\max}=v_0/D\) whenever \(E_m\le E_{\max}\), \(\lambda>1\), and \(\dot s_0<\dot s_{\max}\), with \(\dot s_{\min}:=(v_0/D)/(1+\gamma)\) and \(\dot s_0\) strictly decreasing in \(E_m\). Moreover, any bounded corridor offset in~\Cref{eq:corridor} vanishes at transport endpoints (\(\Delta p(u)=0\) for \(u\in\{0,1\}\)) and satisfies \(\|\Delta p(s)\|_2\le r\).
\end{proposition}
\begin{proof}
Monotonicity and positivity of \(\dot s_0\) follow by differentiating~\Cref{eq:nominal-rate} with respect to \(E_m\ge0\), reaching its minimum \(\dot s_{\min}\) on \([0,E_{\max}]\) at \(E_m=E_{\max}\), while \(\dot s_\lambda=\min\{\lambda\dot s_0,\dot s_{\max}\}\) preserves upper-boundedness. Because \(0\le 4u(1-u)\le 1\) on \([0,1]\) with zeros at \(0\) and \(1\), \(\|\Delta p(s)\|_2=4u(1-u)\|\delta\|_2\le r\) and vanishes at both endpoints.
\end{proof}

\begin{theorem}[Discrete-Time Dissipation of Implicit Impedance]\label{thm:dissipation}
Under \Cref{assump:inertia}, let equilibrium \(\bar z\) be fixed and let \((z^+,v_z^+)=(z+\Delta\widetilde v,\widetilde v)\) follow the gravity-compensated free-motion step of~\Cref{eq:inner-impedance} at frozen inertia \(M_r\). Then the mechanical storage function \(V(z,v_z;\bar z)=\frac12 v_z^T M_r v_z+\frac12(z-\bar z)^T K_p(z-\bar z)\) satisfies, for every step size \(\Delta>0\),
\begin{equation}
\begin{aligned}
 V(z^+,\widetilde v;\bar z)-V(z,v_z;\bar z)={}
 &-\Delta\widetilde v^T K_d\widetilde v-\frac{\Delta^2}{2}\widetilde v^T K_p\widetilde v\\
 &-\frac12(\widetilde v-v_z)^T M_r(\widetilde v-v_z)\le0,
\end{aligned}
\label{eq:discrete-dissipation}
\end{equation}
with strict dissipation whenever \((z,v_z)\neq(\bar z,0)\).
\end{theorem}
\begin{proof}
Writing \(e=z-\bar z\) and \(e^+=z^+-\bar z=e+\Delta\widetilde v\),~\Cref{eq:inner-impedance} gives \(M_r(\widetilde v-v_z)=-\Delta(K_p e^++K_d\widetilde v)\). Completing the square in \(v_z\) yields \(\frac12(\widetilde v^T M_r\widetilde v-v_z^T M_r v_z)=\widetilde v^T M_r(\widetilde v-v_z)-\frac12(\widetilde v-v_z)^T M_r(\widetilde v-v_z)=-\Delta\widetilde v^T K_p e^+-\Delta\widetilde v^T K_d\widetilde v-\frac12(\widetilde v-v_z)^T M_r(\widetilde v-v_z)\). Combining with \(\frac12((e^+)^T K_p e^+-e^T K_p e)=\Delta\widetilde v^T K_p e^+-\frac{\Delta^2}{2}\widetilde v^T K_p\widetilde v\) cancels \(\Delta\widetilde v^T K_p e^+\) and establishes~\Cref{eq:discrete-dissipation}. Zero decrement requires \(\widetilde v=0\) and \(v_z=0\), forcing \(z=\bar z\) via~\Cref{eq:inner-impedance}.
\end{proof}

\begin{theorem}[Multi-Step Sublevel Invariance and Hold Dichotomy]\label{thm:invariance}
Under \Cref{assump:mismatch} with \(x_0\in\mathcal B_m(s_0,\delta_0)\), suppose at every executed step \(k\in\{0,\dots,K_{\rm exec}-1\}\) the torque filter finds an effort-feasible \(\tau_k\) satisfying~\Cref{eq:torque-field-filter} for reserve \(\varepsilon_E\ge\eta_E>0\). Then \(x_k\in\mathcal B_m(s_k,\delta_k)\) holds inductively for every \(k\in\{0,\dots,K_{\rm exec}\}\), whereas any impulse exceeding \(\eta_E\le\varepsilon_E\) halts robot actuation at step \(k+1\) unless braking candidates restore feasibility below \(E_{\max}-\varepsilon_E\). Moreover, at each outer cycle on \(\mathcal B_m\), either task phase progresses strictly at rate \(\dot s\ge\dot s_{\min}>0\), or any equilibrium hold lasts at most finite limit \(T_{\rm hold}>0\) before resuming progress or terminating.
\end{theorem}
\begin{proof}
Base case \(k=0\) holds by assumption. Assuming \(x_k\in\mathcal B_m(s_k,\delta_k)\), outer updates accept \((s_k,\delta_k)\) or advance \((s_{k+1},\delta_{k+1})\) only within the field ceiling, and~\Cref{eq:torque-field-filter} guarantees \(E_m(\widehat x^+(\tau_k),s_{k+1},\delta_k)\le E_{\max}-\varepsilon_E\). Adding \(\eta_E\le\varepsilon_E\) gives \(E_m(x_{k+1},s_{k+1},\delta_k)\le E_{\max}-\varepsilon_E+\eta_E\le E_{\max}\), advancing the induction. An impulse breaking \(\eta_E\le\varepsilon_E\) either finds an admissible braking torque inside the ceiling or triggers immediate robot termination. Because \Cref{prop:corridor} bounds active progression from below by \(\dot s_{\min}\) on \(\mathcal B_m\) and holds expire at finite \(T_{\rm hold}\), infinite livelock is excluded.
\end{proof}

\begin{corollary}[Continuous-Time Inter-Sample Sublevel Invariance]\label{cor:intersample}
Under \Cref{assump:mismatch,assump:intersample}, let the torque-filter reserve absorb both contact mismatch and ZOH sampling margin \(\nu(\Delta):=\frac12 L_E\Delta\), so that \(E_m(x_k,s_k,\delta_k)\le E_{\max}-\nu(\Delta)\) and \(E_m(x_{k+1},s_k,\delta_k)\le E_{\max}-\nu(\Delta)\) hold at consecutive steps. Then continuous-time trajectories obey \(E_m(x(t),s_k,\delta_k)\le E_{\max}\) for every \(t\in[t_k,t_{k+1})\).
\end{corollary}
\begin{proof}
For any \(t\in[t_k,t_{k+1})\), \Cref{assump:intersample} implies \(E_m(x(t),s_k,\delta_k)\le\min\{E_m(x_k,s_k,\delta_k)+L_E(t-t_k),\,E_m(x_{k+1},s_k,\delta_k)+L_E(t_{k+1}-t)\}\le\max\{E_m(x_k,s_k,\delta_k),E_m(x_{k+1},s_k,\delta_k)\}+\frac12 L_E\Delta\le E_{\max}\).
\end{proof}

\begin{proposition}[Clearance Margin Under Sensing Imperfections]\label{prop:obs-margin}
Under \Cref{assump:obs}, if the outer governor admits equilibria using preview margin \(\widehat d\ge d_{\rm preview}\), true surface separation satisfies \(d\ge d_{\rm preview}-\Delta d_{\rm obs}\ge d_{\rm safe}\) whenever \(\Delta d_{\rm obs}\le d_{\rm preview}-d_{\rm safe}\).
\end{proposition}
\begin{proof}
Rearranging \(|\widehat d-d|\le\Delta d_{\rm obs}\) directly gives \(d\ge\widehat d-\Delta d_{\rm obs}\ge d_{\rm preview}-\Delta d_{\rm obs}\).
\end{proof}

\begin{figure}[t]
\centering
\includegraphics[width=\linewidth]{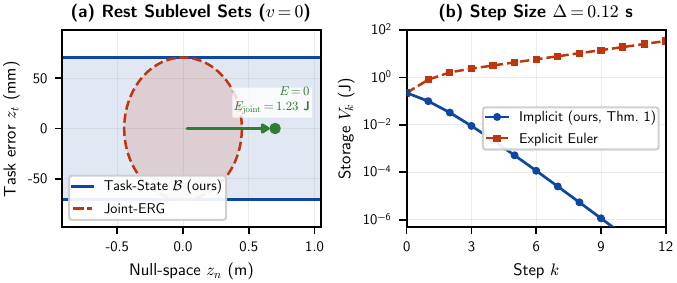}
\caption{\textbf{Scalar Two-Coordinate Illustration of Sublevel Invariance and Implicit Dissipation.} (a) Zero-velocity sublevel sets (\(\kappa=200\)\,N/m, \(k_a=5\)\,N/m, \(E_{\max}=0.5\)\,J): a null-space excursion to \(z_n=0.70\)\,m retains zero task-state energy yet leaves the compact \textsc{Joint-ERG} ellipse (\(E_{\rm joint}=1.225\)\,J). (b) Scalar storage \(V_k\) from \(e_0=50\)\,mm at coarse step \(\Delta=0.12\)\,s: implicit impedance decays monotonically (\Cref{thm:dissipation}), whereas explicit Euler grows unstably.}
\label{fig:scalar-example}
\end{figure}

\begin{example}[Scalar Task with Redundant Null Space]\label{ex:scalar}
Consider a unit-inertia system with configuration \(z=(z_t,z_n)^T\in\R^2\), scalar task coordinate \(p=z_t\), orthogonal null-space coordinate \(z_n\), stiffness \(\kappa=200\,\mathrm{N/m}\), arm weight \(k_a=5\,\mathrm{N/m}\), and ceiling \(E_{\max}=0.5\,\mathrm{J}\). Setting \(z_t^\star=z_n^\star=0\) yields the task-state field \(E(z,v)=\frac12\kappa z_t^2+\frac12(v_t^2+v_n^2)\) alongside the arm-penalized field \(E_{\rm joint}(z,v)=E(z,v)+\frac12 k_a z_n^2\). At rest (\(v=0\)), \Cref{prop:redundancy,prop:bounds} yield the unbounded task-state strip \(|z_t|\le\sqrt{2E_{\max}/\kappa}=70.71\,\mathrm{mm}\) and the strictly smaller compact ellipse \(|z_n|\le\sqrt{2E_{\max}/k_a}=0.447\,\mathrm{m}\); shifting the null space to \(z_n=0.70\,\mathrm{m}\) at rest preserves \(E=0\) while exceeding \(E_{\rm joint}=1.225\,\mathrm{J}>E_{\max}\) (\Cref{fig:scalar-example}a). Along \(z_t\) with \(k_p=180\,\mathrm{N/m}\) and \(k_d=28\,\mathrm{N\,s/m}\), the implicit-impedance step~\Cref{eq:inner-impedance} gives \(\widetilde v_t=(v_t-\Delta k_p e)/(1+\Delta k_d+\Delta^2 k_p)\) and strictly contracts storage energy \(V\) for every \(\Delta>0\) by \Cref{thm:dissipation}, whereas at \(\Delta=0.12\,\mathrm{s}\) explicit Euler exhibits an unstable eigenvalue \(1-18\Delta=-1.16\) (\Cref{fig:scalar-example}b). Under bounded effort \(|\tau|\le\tau_{\max}=10\,\mathrm{N}\) inside \(E\le E_{\max}\), Cauchy--Schwarz bounds the continuous ZOH energy derivative by \(L_E=\sqrt{2E_{\max}}(\sqrt{2\kappa E_{\max}}+\tau_{\max})=24.14\,\mathrm{J/s}\), so \Cref{cor:intersample} at \(\Delta=2\,\mathrm{ms}\) adds margin \(\nu(\Delta)=\frac12 L_E\Delta=0.0241\,\mathrm{J}\) (endpoint ceiling \(0.4759\,\mathrm{J}\)) to guarantee \(E(t)\le E_{\max}\) for all \(t\ge0\).
\end{example}

\noindent\emph{Benchmark Instantiation:} At the bimanual assembly parameters (\(\mathcal I=\{p,h\}\), \(E_{\max}=0.5\)\,J, \(\kappa=2000\)\,N/m, \(\ell=0.1\)\,m, \(k_{\min}=2\)\,J/rad\(^2\), \(T_{\rm hold}=0.6\)\,s, \(d_{\rm preview}=60\)\,mm, \(d_{\rm safe}=50\)\,mm), \Cref{prop:bounds} certifies \(\|p_i-p_i^\star\|_2\le 38.7\)\,mm, \(\theta_i\le 0.684\)\,rad, and \(\|z_{\mathcal H}-z_{\mathcal H}^\star\|_2\le 0.707\)\,rad; \Cref{thm:invariance} preserves sublevel invariance up to \(\eta_E\le\varepsilon_E\) with \(\dot s\ge\dot s_{\min}=0.01818\,\mathrm{s}^{-1}\); and \Cref{prop:obs-margin} absorbs observation errors up to \(\Delta d_{\rm obs}=10\)\,mm.

\section{Experiments}\label{sec:experiment}
Assembly requires grasp retention, housing support, insertion alignment, and qualified release and withdrawal within a kinetic-energy and contact-load budget. We evaluate the dual-arm RealHand A7/L6 task in 500\,Hz PhysX simulations against articulated SOMA-X human motion trajectories across four dimensions: matched scene conditioning and placement--onset shifts, single-channel, budget, and torque-screen ablations, controlled comparisons isolating arm-reference penalties and online timing, multi-trajectory benchmarks against \textsc{SSM}, \textsc{APF}, \textsc{CBF-QP}, and \textsc{Joint-ERG}, the placement--onset operating envelope, and robustness to sensing delay, observation noise, plant--model mismatch, and outer command rate.

\subsection{Manipulation Testbed and Task}\label{sec:testbed}
The simulated testbed models the bimanual RealHand A7--L6 platform. Two 7-DoF RealHand A7 arms mounted on a vertical aluminum column are fitted with 11-joint RealHand L6 multifingered hands, each combining six actuated joints with five kinematically coupled follower phalanges (yielding 26 actuated coordinates out of 36 physical joints). On hardware, each L6 fingertip houses a \(12\times 6\) tactile taxel array providing the physical contact-evidence interface corresponding to \(c\), while an extruded-aluminum tabletop holds the yellow housing and blue key-like part. In this simulated bimanual assembly task, the robot supports the housing with its left hand while grasping, lifting, relocating, and inserting the part with its right hand beside a reaching human. After unloading and release, the robot withdraws both hands and maintains a final dwell. References and contact/support transition tests come from the task controller.

Simulations run in Isaac Lab~\cite{mittal2025isaaclab} using the PhysX rigid-body contact solver at 500 Hz (\(\Delta=2\)\,ms) across a 45 s trial horizon. In the shoulder-midpoint frame, the tabletop center is \((0.699,0,-0.472)\) m and the floor is at \(z=-1.225\) m; initial object poses are nominal. Task references and scene-conditioned phase rates update every 20 ms (50 Hz), admittance offsets update every 50 ms, and inner implicit impedance, torque screening, and actual-state separation verification run at 2 ms.

All evaluated controllers use a 0.5 J field budget and a 30 N object-load limit. Transport requires opposed hand--object contacts and housing stabilization. Transfer and alignment require position and orientation errors within 5 mm and 0.06 rad. Seating requires axial and lateral errors within 3 mm and vertical error within 2 mm. Release requires object support and low residual hand loads. Non-terminal stage conditions must hold for 0.1 s; final dwell requires 2 s. At a stage endpoint, phase waits for its transition gate, with a 5 s timeout.

We define the assembly potential using body-fixed points \(a_1=(0,0,0)^T\), \(a_2=(0.1,0,0)^T\), and \(a_3=(0,0.1,0)^T\) m for each object. For \(X_i=(R_i,p_i)\) and target \(X_i^\star=(R_i^\star,p_i^\star)\),
\begin{equation}
 \Phi_m=\frac{\kappa}{6}\sum_{i\in\{p,h\}}\sum_{a\in\{a_1,a_2,a_3\}}
 \|p_i+R_i a-p_i^\star-R_i^\star a\|^2,
 \label{eq:object-potential}
\end{equation}
where \(p,h\) denote the part and housing and \(\kappa=2000\) N/m. Hand weights are \(k_j=2\) J/rad\(^2\). Its phase derivative accounts for moving targets. A common 0.5 J budget is retained across the evaluated controllers; changing its coordinate penalties changes which motions fit the budget. Spatial adaptation uses a 55 mm transport corridor, with at most 2.5 mm offset change per reference update, an activation radius of \(0.25\) m (released at \(0.28\) m after a \(0.20\) s hold), and a 0.25 rad arm-correction bound.

\subsection{Case-Specific Withdrawal References}\label{sec:case-references}
Vertical withdrawal moves each palm 75 mm upward from the last accepted arm reference. For the bimanual assembly task, the raised family gives the released right palm a world-frame translation \(\Delta p_R=(0.04,0.16,0.32)^T\) m and a 0.4 rad world-vertical rotation. At withdrawal reference knots with normalized phase \(u\in[0,1]\), the Cartesian targets are
\begin{equation}
 \begin{aligned}
 p_R(u)&=p_R^0+u\Delta p_R,\\
 R_R(u)&=R_z(0.4u)R_R^0.
 \end{aligned}
 \label{eq:raised-release}
\end{equation}
Here \(p_R^0,R_R^0\) are the right-palm pose computed from the last accepted arm reference captured at the first unload command and \(R_z(\theta)\) is a world-vertical rotation by \(\theta\). Both withdrawal families use the same 75 mm upward left-palm reference and the same object-pose objectives. At each knot, the task controller solves bounded arm IK and interpolates the resulting joint references. A protected-object guard requires at least 8 mm reference clearance from the seated part and housing; equilibrium clearance screening uses current and forecast human geometry. Self-contact, object-load, support, and completion gates remain enforced by the native controller.

\subsection{Human Motion and Evaluation Conditions}\label{sec:actor-infrastructure-and-observation-conditions}
External human geometry uses the parametric NVIDIA SOMA-X body model~\cite{saito2026soma}, represented simultaneously by its skinned triangular visual mesh and 24 kinematic PhysX convex-hull link colliders equipped with live contact-force reporting against all robot and object links. We drive the human rig using an upright two-pass reaching trajectory at 100 Hz that approaches the tabletop workspace, pauses near shoulder height, reaches across the transfer zone, and retracts cleanly while keeping the torso upright (initial hip-to-chest pitch \(2.4^\circ\), peak \(3.6^\circ\)) and feet planted on the floor \(z=-1.225\) m without nonphysical interpenetration. Human motion runs open-loop in kinematics relative to task phase; unlike non-colliding kinematic obstacles, any unintended robot--human contact generates real PhysX impulses.

We define three matched conditions using this reaching motion. \emph{Case A}, the anchor, places the human at \((0,1.13,0)\) m with world-vertical rotation \(-\pi/2\); motion begins at 7.0 s. \emph{Case B} shifts the human 10 mm closer to the robot, to \((0,1.12,0)\) m, with the same 7.0 s onset. \emph{Case C} retains the Case A placement and starts human motion earlier at 6.5 s. Human trajectory, yaw, testbed, initial robot--object state, task controller, and 45 s horizon remain fixed. The \SceneOn{} conditions were specified before execution; the matched \SceneOff{} controls were executed identically with scene conditioning disabled.

\begin{figure*}[t]
\centering
{\footnotesize
\makebox[.325\linewidth]{(a) Approach scene, 7.60 s}\hfill
\makebox[.325\linewidth]{(b) \SceneOff{}, 8.69 s}\hfill
\makebox[.325\linewidth]{(c) \SceneOn{} (ours), 8.69 s}\par}
\includegraphics[width=.99\textwidth]{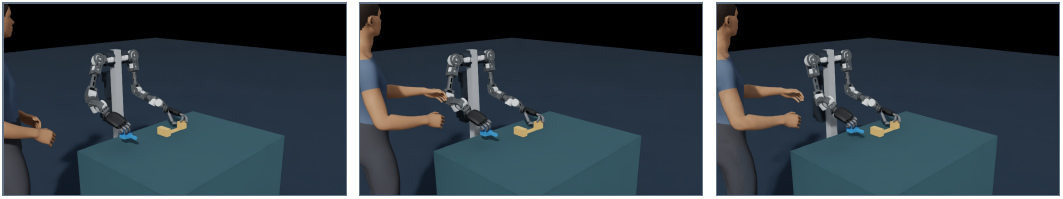}
\caption{\textbf{Robot Response to the Moving SOMA-X Human Collider.} (a) Scene configuration at transfer approach (7.60 s). (b,c) Matched states at 8.69 s. Under \SceneOff{}, the robot's right arm impacts the SOMA-X forearm (\(-4.02\)\,mm signed separation, 123.3\,N peak contact force) and triggers an energy-ceiling stop of the robot at 8.72\,s, whereas the \SceneOn{} controller detours in the transport corridor and clears the human arm (84.95\,mm separation, 0.0\,N contact) en route to task completion. Camera, human trajectory, testbed, task, and initial state are matched.}
\label{fig:human-scene}
\end{figure*}

\begin{figure*}[t]
\centering
{\footnotesize\legendline{taskred}{\SceneOff{}}\qquad\legenddash{taskblue}{\SceneOn{} (ours)}\par}
\includegraphics[width=.99\textwidth]{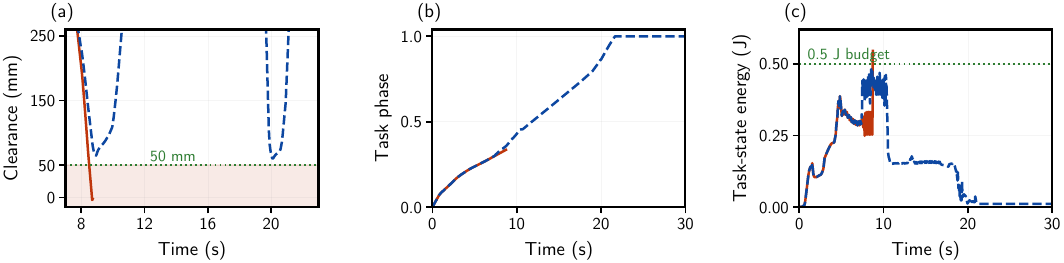}
\caption{\textbf{Clearance, Progress, and Task-State Energy in Case A.} (a) Robot--human clearance with the 50 mm margin. The \SceneOff{} arm impacts the SOMA-X forearm at 8.69 s (\(-4.02\)\,mm signed distance, 123.3\,N peak contact force) and robot execution halts at 8.72 s. (b) Task phase; \SceneOn{} finishes insertion, withdrawal, and final dwell at 22.86 s. (c) \SceneOff{} breaches the 0.5 J ceiling at impact (0.564 J), whereas \SceneOn{} stays below 0.482 J throughout the 45 s record. Curves show states sampled every 2 ms; \Cref{tab:human-results} reports reconstructed separation bounds.}
\label{fig:human-clearance}
\end{figure*}

At each 2 ms step, 24 human convex segments are evaluated against 61 collision shapes (48 robot link and hand shapes, 11 manipulated-object shapes, and 2 fixed-testbed shapes). Forecasts extrapolate current poses using causal velocities estimated from past observations; future motion frames are unavailable to the controller. \Cref{fig:human-scene} compares matched executed states, and \Cref{fig:human-clearance} plots clearance, task phase, and energy in Case A.

\subsection{Assembly Completion and Scene Separation}\label{sec:human-response}
We compare \SceneOn{}, which adapts spatial references and phase to observed human motion, with \SceneOff{}, which disables those scene responses. Both retain the task-state field, energy-dependent nominal phase regulation, contact and torque controllers, and physical gates. Each pair shares the testbed, human motion and placement, initial state, 0.12 rad preload, and 45 s duration.

For each complete 45 s record, we assess separation by reconstructing all 22,501 states sampled at 2 ms intervals, including robot and human geometry and the manipulated objects. For an early termination, we reconstruct the executed prefix and report noncompletion and peak human contact force separately. For each represented convex robot or grasped-object shape \(A_j\) and human segment \(H_j\), we compute the support-plane gap
\begin{equation}
 \begin{aligned}
 \underline d_j(n)&=-\sigma_{A_j}(-n)-\sigma_{H_j}(n),\\
 \sigma_B(n)&=\max_{y\in B}n^Ty,
 \end{aligned}
 \label{eq:support-gap}
\end{equation}
where \(\sigma_B\) is the support function of convex shape \(B\) and \(n\) is a unit closest-pair normal directed from \(H_j\) toward \(A_j\). A positive gap establishes separation of the represented convex shapes at each sampled state; negative values measure geometric penetration during physical collision. We require a 50 mm robot--human margin, zero human contact force, and nonintersection for fixed-testbed pairs. Completion is evaluated independently from contact, release, and final-dwell conditions. \Cref{tab:human-results} reports Case A.

\begin{table}[t]
\centering
\caption{Case A: assembly completion and scene separation over 45 s. Separation bounds, below-margin counts, and peak human contact force use states reconstructed at 2 ms intervals. Mint and salmon mark satisfied and unsatisfied full-task criteria.}
\label{tab:human-results}
\small
\setlength{\tabcolsep}{4pt}
\begin{tabular}{@{}lrr@{}}
\toprule Metric & \shortstack{\textsc{Scene-}\\\textsc{Disabled}} & \shortstack{\textsc{Scene-}\\\textsc{Aware}}\\
\midrule
Minimum separation bound (mm) & \cellcolor{losssalmon}-4.019 & \cellcolor{oursmint}59.972\\
States below 50 mm & \cellcolor{losssalmon}116 & \cellcolor{oursmint}0\\
Peak human contact force (N) & \cellcolor{losssalmon}123.3 & \cellcolor{oursmint}0.0\\
Full physical task & no (robot halt 8.72 s) & yes\\
Full-task indicator \(S_{\Delta}\) & \cellcolor{losssalmon}0 & \cellcolor{oursmint}1\\
Final-dwell milestone (s) & -- & 22.86\\
Peak task-state energy (J) & 0.564 & 0.482\\
Peak object contact load (N) & 11.09 & 11.09\\
Maximum part-target shift (mm) & 0.0 & 55.0\\
Final depth error (mm) & 35.092 & 1.846\\
\bottomrule
\end{tabular}
\end{table}

With physical SOMA-X colliders enabled, \SceneOff{} fails the Case A encounter (\Cref{tab:human-results}): the robot's right arm collides with the reaching human forearm during transfer, reaching \(-4.019\)\,mm signed separation at 8.686 s with 123.3 N peak contact force and breaching the task-energy ceiling (0.564 J) at 8.724 s. In contrast, \SceneOn{} deflects the grasped part by up to 55.0 mm inside the transport corridor, completes grasping, insertion (1.846 mm final depth error), release, raised withdrawal, and final 2 s dwell at 22.86 s, and maintains a minimum separation of 59.972 mm with zero states below 50 mm and zero human contact force.

Nominal impedance torque passes the one-step contact-dynamics field screen in the \SceneOn{} execution without corrective torque search. When physical human collision spikes task energy in \SceneOff{}, even exhaustive candidate screening cannot restore feasibility under the 0.498 J ceiling and robot execution halts safely.

\subsection{Sensitivity to Human Placement and Motion Onset}\label{sec:scene-sensitivity}
To assess if the Case A response persists under closer stances and earlier timing, we repeat the matched comparison in Cases B and C. \Cref{tab:scene-sensitivity} summarizes all six executions at 2 ms sampling resolution.

\begin{table}[t]
\centering
\caption{Matched scene placement and onset conditions. \(d\) is minimum sampled separation bound (mm), \(N\) counts states below 50 mm, \(F_{\rm off}\) and \(F_{\rm on}\) give peak human contact force (N), and off/on denotes scene filtering. \(y_H\) is world lateral placement. Mint and salmon mark satisfied and unsatisfied full-task criteria.}
\label{tab:scene-sensitivity}
\small
\setlength{\tabcolsep}{2.5pt}
\begin{tabular}{@{}lrrrrrrr@{}}
\toprule
Case & \(y_H\) (m) & Onset (s) & \(d_{\rm off}\) & \(d_{\rm on}\) & \(N_{\rm off}\) & \(N_{\rm on}\) & \(F_{\rm off}/F_{\rm on}\)\\
\midrule
A & 1.13 & 7.0 & \cellcolor{losssalmon}-4.019 & \cellcolor{oursmint}59.972 & \cellcolor{losssalmon}116 & \cellcolor{oursmint}0 & 123.3 / 0.0\\
B & 1.12 & 7.0 & \cellcolor{losssalmon}-4.205 & \cellcolor{oursmint}58.975 & \cellcolor{losssalmon}811 & \cellcolor{oursmint}0 & 67.9 / 0.0\\
C & 1.13 & 6.5 & \cellcolor{losssalmon}-12.130 & \cellcolor{oursmint}54.910 & \cellcolor{losssalmon}121 & \cellcolor{oursmint}0 & 100.4 / 0.0\\
\bottomrule
\end{tabular}
\end{table}

Scene conditioning preserves the 50 mm sampled margin and completes the full assembly across every condition, maintaining minimum separation bounds of 54.910--59.972 mm and zero human contact force. Each \SceneOn{} execution completes final dwell at 22.86, 23.20, and 22.82 s in Cases A, B, and C, with peak field energy bounded below 0.482 J and peak object load at 11.09 N. Conversely, every \SceneOff{} execution collides with the SOMA-X arm during transfer and terminates robot execution prematurely: Cases A and C breach the energy ceiling at 8.724 and 8.190 s after 123.3 N and 100.4 N impacts, while Case B sustains 67.9 N contact and loses part grasp opposition at 17.126 s after 811 below-margin states.

\subsection{Component, Budget, and Torque-Screen Ablations}\label{sec:route-ablation}
\begin{figure*}[!t]
\centering
{\footnotesize\legenddash{taskgreen}{\Full{} (ours)}\qquad\legendline{taskred}{\RouteOnly{}}\qquad\legendline{taskblue}{\Reduced{}}\par}
\includegraphics[width=.99\textwidth]{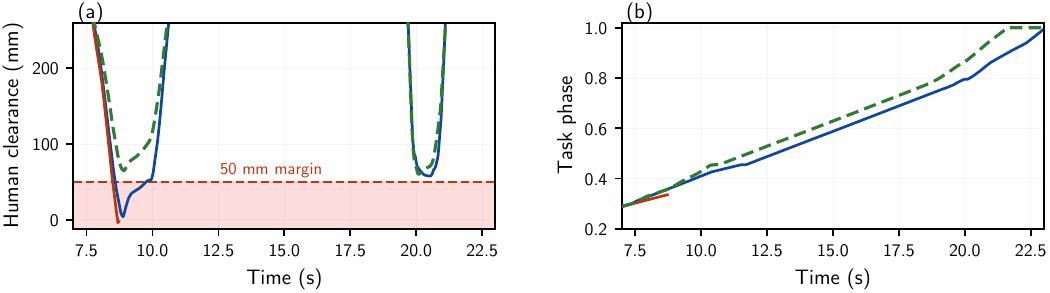}
\caption{\textbf{Effect of Scene Adaptation Across Pass 1 and Withdrawal.} All three controllers declare the raised withdrawal family. (a) During the transfer encounter around 8.7 s, \RouteOnly{} impacts the SOMA-X arm (\(-4.02\)\,mm, 123.3\,N) and the robot halts at 8.72 s before withdrawal begins; \Reduced{} avoids collision (0.0\,N contact) through phase modulation yet drops to 3.86\,mm clearance (587 states below 50\,mm), whereas \Full{} maintains at least 59.97\,mm across all 22,501 samples. (b) Task phase evolution showing early robot termination for \RouteOnly{} and delayed dwell completion (24.34 vs.\ 22.86 s) for \Reduced{}.}
\label{fig:release-route-ablation}
\end{figure*}

We evaluate five ablation configurations on Case~A configured with the raised withdrawal family: \RouteOnly{} (scene withdrawal family only), \Reduced{} (online phase regulation and equilibrium holds without spatial searches), \textsc{Spatial-Only} (transport corridor, null-space posture search, and equilibrium holds at nominal phase rate), \textsc{No-Posture} (transport corridor and online phase regulation without null-space posture search), and \Full{}. All five retain the task-state field, contact and torque controllers, physical gates, testbed, and 45 s horizon. \Cref{fig:release-route-ablation} illustrates the \RouteOnly{}, \Reduced{}, and \Full{} trajectories, and \Cref{tab:component-ablation} summarizes all Case~A ablations alongside the disturbance stress test of \Cref{thm:invariance}.

\begin{table}[t]
\centering
\caption{Case A component and torque-screen ablations. Bare times denote dwell completion while \textsc{Halt} and \textsc{Grasp} denote early robot energy halt or opposition loss; \(d_{\min}\) is minimum separation (mm), \(N\) counts states below 50\,mm, \(F_H\) is peak human force (N), and \(E_{\rm peak}\) is peak energy (J).}
\label{tab:component-ablation}
\footnotesize
\setlength{\tabcolsep}{2.2pt}
\begin{tabular}{@{}lrrrrrr@{}}
\toprule Variant & Outcome & \(d_{\min}\) & \(N\) & \(F_H\) & \(E_{\rm peak}\) & \(S_\Delta\)\\
\midrule
\RouteOnly{} & Halt 8.72\,s & \cellcolor{losssalmon}-4.02 & \cellcolor{losssalmon}116 & 123.3 & 0.564 & \cellcolor{losssalmon}0\\
\Reduced{} & 24.34\,s & 3.86 & \cellcolor{losssalmon}587 & 0.0 & 0.456 & \cellcolor{losssalmon}0\\
\textsc{Spatial-Only} & 26.16\,s & 31.19 & \cellcolor{losssalmon}242 & 0.0 & 0.436 & \cellcolor{losssalmon}0\\
\textsc{No-Posture} & 24.68\,s & 6.15 & \cellcolor{losssalmon}618 & 0.0 & 0.489 & \cellcolor{losssalmon}0\\
\Full{} & 22.86\,s & \cellcolor{oursmint}59.97 & \cellcolor{oursmint}0 & 0.0 & 0.482 & \cellcolor{oursmint}1\\
\midrule
\textsc{Screened (+18\,Nm)} & Halt 8.59\,s & 104.08 & 0 & 0.0 & 0.509 & \cellcolor{losssalmon}0\\
\textsc{Unscreened (+18\,Nm)} & Grasp 8.59\,s & 102.75 & 0 & 0.0 & 0.541 & \cellcolor{losssalmon}0\\
\bottomrule
\end{tabular}
\end{table}

Removing any single response channel breaks the 50 mm margin (\Cref{tab:component-ablation}). Without spatial or phase adaptation during transfer, \RouteOnly{} impacts the human arm at 8.686 s (123.3 N) and halts the robot at 8.724 s. Removing spatial searches (\Reduced{}), omitting online phase acceleration (\textsc{Spatial-Only}), or omitting null-space posture adaptation (\textsc{No-Posture}) each completes physical assembly with zero human contact, yet minimum clearance drops to 3.858 mm (587 below-margin states), 31.191 mm (242 states), and 6.154 mm (618 states). Only \Full{} coordinates all three channels to preserve 59.972 mm clearance while finishing fastest at 22.862 s.

Adding an external \(+18\)\,N\,m shoulder torque pulse over 8.50--8.65\,s isolates \Cref{thm:invariance}. Enabling the one-step screen halts the robot at 8.586\,s when no candidate satisfies the 0.498\,J ceiling, keeping opposed grasp intact, whereas bypassing the screen applies unscreened actuator torques up to 0.541\,J and breaks opposed right-hand grasp contact at 8.592\,s.

\subsection{Closed-Loop Criterion and Phase Comparisons}\label{sec:criterion-phase-comparison}
Preceding comparisons retain the proposed field. To test how excluding arm-reference error shapes closed-loop feasibility, we add the arm-reference penalty while retaining the same field budget:
\begin{equation}
 E_{\rm joint}(x,s,\delta)-E_m(x,s,\delta)=\frac12\sum_{j\in\mathcal A}k_j(z_j-z_j^\star(s))^2,
 \label{eq:field-comparison}
\end{equation}
where \(\mathcal A\) contains the 14 arm joint coordinates and \(k_j=5\) J/rad\(^2\). \textsc{Task-Field} uses \(E_m\); \textsc{Arm-Penalized} uses \(E_{\rm joint}\) in every reference, phase, and torque evaluation. Object-pose and hand-posture terms, kinetic energy, and the underlying controller are unchanged. We test both criteria at human-motion onsets of 1.0 and 7.0 s with Case A placement; the 7.0 s condition matches the \Full{} anchor.

The \Full{} trajectory illustrates what the added term restricts. Across outer-command instants prior to unloading, \(E_m\) stays below 0.456 J (peaking at 0.482 J overall). Adding the nominal arm-reference deviation raises \(E_{\rm joint}\) to a peak of 2.736 J at 8.92 s during the Pass 1 detour and exceeds the 0.5 J budget at 777 pre-release instants. Closed-loop comparison tests how enforcing each criterion dynamically changes completion.

A second comparison tests how online scene-conditioned timing compares against an anchor-calibrated static schedule across onset perturbations. Both controllers retain \(E_m\); only the phase-multiplier selector changes. \textsc{Online} uses the scene forecast described in \Cref{sec:admission}. \textsc{Frozen} uses a phase-indexed multiplier schedule calibrated from the Case A \Full{} execution. We evaluate human-motion onsets at 6.0, 6.5, and 8.0 s, flanking the 7.0 s calibration onset.

All ten controlled trials share the Case A initial state, raised withdrawal family, and 45 s deadline. Within each pair, only the declared criterion or phase selector differs; spatial search bounds, manipulation controller, 0.5 J budget, and physical gates remain fixed. \Cref{tab:criterion-phase} reports every trial, distinguishing conservative energy stops from physical human impacts via peak contact force \(F_H\).

\begin{table*}[t]
\centering
\caption{Controlled Criterion and Phase Comparisons. All ten trials use the Case A placement and a 45 s deadline. The onset is the start of human motion. \(t_C\) is physical completion time including dwell; \(t_{\rm stop}\) is robot termination time for an incomplete execution. Minimum sampled separation \(\underline d_{\min}\) and peak human contact force \(F_H\) cover the executed record. \(S_\Delta\) requires completion, the 50 mm margin, and zero contact violation across all 2 ms samples. A dash denotes an inapplicable time. Mint marks completion with full-horizon clearance. Salmon marks noncompletion.}
\label{tab:criterion-phase}
\small
\setlength{\tabcolsep}{4.5pt}
\begin{tabular}{@{}llrrrrrr@{}}
\toprule Comparison & Controller & Onset (s) & \(t_C\) (s) & \(t_{\rm stop}\) (s) & \(\underline d_{\min}\) (mm) & \(F_H\) (N) & \(S_\Delta\)\\
\midrule
Criterion & \textsc{Task-Field} & 1.0 & -- & \cellcolor{losssalmon}3.040 & -9.948 & 100.4 & \cellcolor{losssalmon}0\\
Criterion & \textsc{Arm-Penalized} & 1.0 & -- & \cellcolor{losssalmon}3.040 & -7.677 & 0.0 & \cellcolor{losssalmon}0\\
Criterion & \textsc{Task-Field} & 7.0 & \cellcolor{oursmint}23.262 & -- & 59.098 & 0.0 & \cellcolor{oursmint}1\\
Criterion & \textsc{Arm-Penalized} & 7.0 & -- & \cellcolor{losssalmon}4.352 & 351.938 & 0.0 & \cellcolor{losssalmon}0\\
\midrule
Phase & \textsc{Online} & 6.0 & -- & \cellcolor{losssalmon}7.062 & 181.788 & 0.0 & \cellcolor{losssalmon}0\\
Phase & \textsc{Frozen} & 6.0 & -- & \cellcolor{losssalmon}7.594 & -10.014 & 473.6 & \cellcolor{losssalmon}0\\
Phase & \textsc{Online} & 6.5 & \cellcolor{oursmint}23.162 & -- & 54.910 & 0.0 & \cellcolor{oursmint}1\\
Phase & \textsc{Frozen} & 6.5 & -- & \cellcolor{losssalmon}8.204 & -7.701 & 23.6 & \cellcolor{losssalmon}0\\
Phase & \textsc{Online} & 8.0 & \cellcolor{oursmint}24.102 & -- & 56.917 & 0.0 & \cellcolor{oursmint}1\\
Phase & \textsc{Frozen} & 8.0 & \cellcolor{oursmint}24.282 & -- & 57.689 & 0.0 & \cellcolor{oursmint}1\\
\bottomrule
\end{tabular}
\end{table*}

At the 7.0 s onset, \textsc{Task-Field} completes assembly cleanly (\(S_\Delta=1\), 59.098 mm minimum separation, 0.0 N contact), whereas \textsc{Arm-Penalized} exhausts torque candidates and halts the robot at 4.352 s during part acquisition (\(0.5049\)\,J ceiling breach) even while far from the human (\(351.9\)\,mm separation). Penalizing arm-configuration deviation from nominal posture therefore consumes the shared field budget and blocks necessary manipulation motion. At the 1.0 s onset, the human arrives before acquisition completes and both controllers expire equilibrium holds and halt the robot at 3.040 s (with \textsc{Task-Field} registering 100.4 N transient contact before hold expiry).

Online phase adaptation sharpens the safe-timing boundary around the 7.0 s calibration anchor (\Cref{tab:criterion-phase}). At the 6.5 s onset, \textsc{Online} completes assembly with 54.910 mm clearance and zero human contact, whereas \textsc{Frozen} impacts the human (23.6 N peak contact, \(-7.701\)\,mm signed distance, 131 below-margin states) and halts the robot at 8.204 s. Under an even earlier 6.0 s onset, neither method completes, yet their robot termination modes differ cleanly: \textsc{Online} triggers a conservative energy stop of the robot at 7.062 s with 181.788 mm clearance and zero human contact, while \textsc{Frozen} collides hard with the human arm (473.6 N peak force, \(-10.014\)\,mm) before halting the robot at 7.594 s. Both methods succeed when onset relaxes to 8.0 s.

\subsection{Comparison With Control-Theoretic Baselines Across Diverse Human Motions}\label{sec:baselines}
To assess generalization beyond a single reaching trajectory, we generate three additional anatomically upright SOMA-X motion trajectories matching the \(3.6^\circ\) peak torso tilt, floor contact, and minimum 348\,mm initial clearance of the standard reaching trajectory: a lateral sweep across transfer and withdrawal, an overhead descending reach, and a \(1.6\times\) faster intrusion. Across all four trajectories, we compare \SceneOff{} and \Full{} against four control-theoretic baselines sharing identical inner impedance, force allocation, one-step torque screening, and physical gates:
\begin{enumerate}
\item \textsc{SSM} (ISO/TS 15066 Speed and Separation Monitoring~\cite{marvel2017ssm}): scales phase rate linearly to zero between 0.25\,m and 0.06\,m current/forecast clearance and holds arm equilibrium when separation reaches 0.06\,m.
\item \textsc{APF} (Operational-space Artificial Potential Field~\cite{khatib1986avoidance,flacco2012depth}): maps inverse-distance repulsive velocities on the top-3 closest right-side pairs within 0.25\,m into bounded right-arm joint displacements at nominal phase rate.
\item \textsc{CBF-QP} (Linearized Control Barrier Function QP~\cite{ames2017cbf}): solves a 7-DoF convex quadratic program every 20\,ms minimizing tracking increment deviation subject to discrete linearized barrier inequalities \(n_j^T(J_{p,j}\Delta z_R-v_{H,j}\Delta t)\ge -0.35(d_j-0.055)\) with soft-slack fallback.
\item \textsc{Joint-ERG} (Explicit Reference Governor with joint penalty~\cite{gautam2026cerg}): evaluates \(E_{\rm joint}\) (\(k_{\rm arm}=5\)\,J/rad\(^2\)) and scales phase rate by the minimum of normalized energy and separation margins without spatial detours.
\end{enumerate}

\begin{figure*}[!t]
\centering
\includegraphics[width=.99\textwidth]{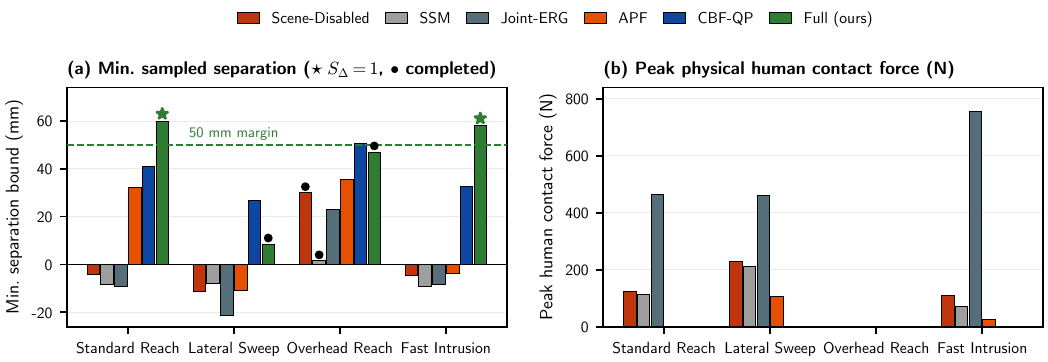}
\caption{\textbf{Multi-Trajectory Baseline Comparison Across Four SOMA-X Human Motions.} Outcomes over 24 closed-loop simulations spanning standard reaching, lateral sweeping, overhead reaching, and a \(1.6\times\) faster intrusion. (a) Minimum sampled separation bound (mm) relative to the 50\,mm margin, marking full-task passes (\(S_\Delta=1\)) and physical completions. (b) Peak human contact force (N). Only \Full{} completes all four scenarios with zero human contact.}
\label{fig:baseline-multiclip}
\end{figure*}

\begin{table*}[t]
\centering
\caption{Baseline comparison across four SOMA-X human motion trajectories (500\,Hz PhysX, Case A placement and onset). Columns report completion count, zero-contact count, full-margin count \(S_\Delta=1\), per-trajectory minimum separation (mm) and peak human force (N), and standard-reaching P95 outer planner latency (ms).}
\label{tab:baseline-multiclip}
\small
\setlength{\tabcolsep}{4.0pt}
\begin{tabular}{@{}lrrrrrrrr@{}}
\toprule Method & Comp. & 0\,N & \(S_\Delta=1\) & Reach \(d_{\min}/F_H\) & Sweep \(d_{\min}/F_H\) & Overh. \(d_{\min}/F_H\) & Fast \(d_{\min}/F_H\) & P95 (ms)\\
\midrule
\SceneOff{} & 1/4 & 1/4 & 0/4 & \(-4.02\) / 123.3 & \(-11.13\) / 229.9 & 30.01 / 0.0 & \(-4.46\) / 110.9 & 0.19\\
\textsc{SSM} & 1/4 & 1/4 & 0/4 & \(-8.22\) / 113.6 & \(-8.04\) / 211.5 & 1.52 / 0.0 & \(-9.17\) / 70.5 & 2.94\\
\textsc{Joint-ERG} & 0/4 & 1/4 & 0/4 & \(-9.11\) / 464.4 & \(-21.21\) / 460.3 & 23.11 / 0.0 & \(-8.43\) / 756.2 & 3.06\\
\textsc{APF} & 0/4 & 2/4 & 0/4 & 32.26 / 0.0 & \(-10.80\) / 105.7 & 35.59 / 0.0 & \(-3.76\) / 24.2 & 1.18\\
\textsc{CBF-QP} & 0/4 & \cellcolor{oursmint}4/4 & 0/4 & 41.08 / 0.0 & 26.93 / 0.0 & 50.43 / 0.0 & 32.69 / 0.0 & 1.23\\
\Full{} & \cellcolor{oursmint}4/4 & \cellcolor{oursmint}4/4 & \cellcolor{oursmint}2/4 & \cellcolor{oursmint}59.97 / 0.0 & 8.55 / 0.0 & 47.06 / 0.0 & \cellcolor{oursmint}58.06 / 0.0 & 57.48\\
\bottomrule
\end{tabular}
\end{table*}

\Cref{fig:baseline-multiclip} and \Cref{tab:baseline-multiclip} clarify why velocity-only regulation and uncoordinated spatial avoidance fall short. Stopping robot motion below 60\,mm clearance leaves \textsc{SSM} exposed to the moving human arm, incurring 70.5--211.5\,N impacts across three trajectories and a 1.52\,mm near-contact during the overhead reach. Penalizing arm configuration in \textsc{Joint-ERG} throttles execution prematurely, incurring 460.3--756.2\,N impacts on three trajectories and timing out during part acquisition along the overhead arc. Both \textsc{APF} and \textsc{CBF-QP} deflect the arm within 1.18--1.48\,ms at the 95th percentile, and \textsc{CBF-QP} eliminates physical impact across all four trajectories (26.93--50.43\,mm clearance). Moving the arm away from an unadapted grasped-object reference, however, drives \(\Phi_m\) across the 0.5\,J ceiling and halts every trial during transfer (8.13--9.19\,s). Only \Full{} coordinates object corridor detours, null-space postures, and online phase rates within the shared budget, completing assembly across all four trajectories (22.82--24.02\,s) with zero human contact. It satisfies \(S_\Delta=1\) on standard (59.97\,mm) and fast (58.06\,mm) reaches, increases overhead clearance from 30.01\,mm to 47.06\,mm (reducing below-margin samples from 332 to 74), and converts the 229.9\,N lateral-sweep collision into a zero-contact completion (8.55\,mm clearance at the 55\,mm corridor bound).

\subsection{Placement--Onset Operating Envelope and Budget Sensitivity}\label{sec:operating-envelope}
\begin{figure*}[!t]
\centering
\includegraphics[width=.99\textwidth]{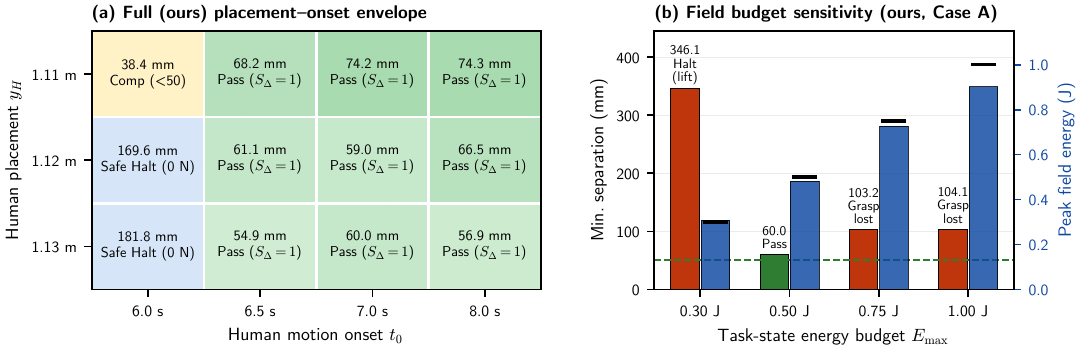}
\caption{\textbf{Closed-Loop Operating Envelope and Field Budget Sensitivity.} (a) Outcomes for \Full{} across twelve combinations of lateral placement \(y_H\) and onset \(t_0\) under standard reaching: all twelve runs incur 0.0\,N human contact, nine pass all full-task criteria (\(S_\Delta=1\)), one completes below 50\,mm, and two early 6.0\,s encounters trigger zero-contact robot energy halts. (b) Sensitivity to \(E_{\max}\) in Case~A: raising the budget from 0.30\,J enables lift completion at 0.50\,J, whereas loosening to 0.75--1.00\,J permits large transients that break grasp opposition during insertion.}
\label{fig:operating-envelope}
\end{figure*}

We map the closed-loop operating envelope of \Full{} across a \(3\times 4\) grid of human lateral placements \(y_H\in\{1.11,1.12,1.13\}\)\,m and motion onsets \(t_0\in\{6.0,6.5,7.0,8.0\}\)\,s under standard reaching, alongside a four-level budget variation \(E_{\max}\in\{0.30,0.50,0.75,1.00\}\)\,J at Case~A (\Cref{fig:operating-envelope}).

Across all twelve placement--onset runs, \Full{} never makes physical contact with the human arm (0.0\,N throughout; \Cref{fig:operating-envelope}a). For every onset \(t_0\ge 6.5\)\,s across all three placements, all nine trials complete full assembly with \(S_\Delta=1\) (54.9--74.3\,mm separation). Advancing onset to 6.0\,s transitions smoothly from safe reduced-margin completion at \(y_H=1.11\)\,m (38.4\,mm, 0.0\,N) to conservative zero-contact robot halts at \(y_H=1.12\) and \(1.13\)\,m (169.6 and 181.8\,mm clearance at termination).

Budget variation reveals a two-sided operating window (\Cref{fig:operating-envelope}b). At \(E_{\max}=0.30\)\,J, nominal lift acceleration crosses the energy ceiling (0.309\,J) and halts the robot safely during lift at 5.734\,s (346.1\,mm clearance). At \(0.50\)\,J, \Cref{prop:bounds} limits part excursion to 38.7\,mm and preserves grasp integrity through completion. Loosening \(E_{\max}\) to 0.75 or 1.00\,J relaxes those coordinate bounds to 47.4--54.8\,mm, letting peak field energy reach 0.727 and 0.902\,J until insertion transients break opposed right-hand grasp contact at 15.956 and 15.796\,s.

\subsection{Robustness to Sensing Imperfections, Model Mismatch, and Command Rate}\label{sec:robustness}
Nominal baseline trials supply noise-free obstacle poses every 20\,ms and assume exact object mass, inertia, and Coulomb friction inside the controller. To evaluate closed-loop sensitivity when these assumptions break, we run eighteen perturbations from Case~A (\Cref{tab:robustness}). Thirteen trials vary plant and sensing conditions under nominal allocation: causal obstacle-pose delays of 40 and 80\,ms, isotropic 10\,mm Gaussian segment-position noise (applied alone and combined with 40\,ms delay), simulator friction variations across \(\mu\in\{0.50,0.60,0.80,0.90\}\) against a 0.70 controller model, object mass-and-inertia scaling across \(\{0.75,0.90,1.10,1.25\}\times\) nominal, and a reduced 20\,Hz outer command rate (50\,ms period). Five additional runs re-test the nominal plant and intermediate mismatches (\(\mu\in\{0.60,0.80\}\) and \(\{0.90,1.10\}\times\) mass) under conservative contact-force allocation (\(\hat\mu=0.55\), \(1\)\,N hard right-hand normal floor, force gain 0.25, admittance cap 0.04\,rad). True geometry still drives PhysX dynamics and post-hoc separation audits, whereas only controller observations, plant parameters, update rate, and allocation margins change.

\begin{table}[t]
\centering
\caption{Case A robustness across sensing lag/noise, unmodeled friction and mass, 20\,Hz outer rate, and conservative contact-force allocation (\textsc{Cons.\ alloc.}: \(\hat\mu=0.55\), \(1\)\,N hard normal floor, force gain 0.25, admittance cap 0.04\,rad). Outcome tags follow \Cref{tab:component-ablation}; \textsc{Load} marks expiry of the 30\,N object-load guard during unloading.}
\label{tab:robustness}
\footnotesize
\setlength{\tabcolsep}{2.2pt}
\begin{tabular}{@{}lrrrrrr@{}}
\toprule Perturbation & Outcome & \(d_{\min}\) & \(N\) & \(F_H\) & \(E_{\rm peak}\) & \(S_\Delta\)\\
\midrule
Nominal (0\,ms, 50\,Hz) & 22.86\,s & \cellcolor{oursmint}59.97 & \cellcolor{oursmint}0 & 0.0 & 0.482 & \cellcolor{oursmint}1\\
Obs.\ delay 40\,ms & 22.88\,s & \cellcolor{oursmint}58.81 & \cellcolor{oursmint}0 & 0.0 & 0.473 & \cellcolor{oursmint}1\\
Obs.\ delay 80\,ms & 22.96\,s & \cellcolor{oursmint}58.06 & \cellcolor{oursmint}0 & 0.0 & 0.481 & \cellcolor{oursmint}1\\
Obs.\ noise 10\,mm & 20.64\,s & \cellcolor{oursmint}53.92 & \cellcolor{oursmint}0 & 0.0 & 0.504 & \cellcolor{oursmint}1\\
Delay 40\,ms + noise 10\,mm & 20.62\,s & \cellcolor{oursmint}53.73 & \cellcolor{oursmint}0 & 0.0 & 0.504 & \cellcolor{oursmint}1\\
\midrule
Friction 0.50 (nom.\ 0.70) & Halt 4.80\,s & 343.83 & 0 & 0.0 & 0.509 & \cellcolor{losssalmon}0\\
Friction 0.60 (nom.\ 0.70) & Halt 19.76\,s & 69.95 & 0 & 0.0 & 0.507 & \cellcolor{losssalmon}0\\
Friction 0.80 (nom.\ 0.70) & Grasp 14.88\,s & 65.61 & 0 & 0.0 & 0.484 & \cellcolor{losssalmon}0\\
Friction 0.90 (nom.\ 0.70) & Grasp 15.04\,s & 72.34 & 0 & 0.0 & 0.483 & \cellcolor{losssalmon}0\\
Object mass \(0.75\times\) & Grasp 20.92\,s & 54.65 & 0 & 0.0 & 0.481 & \cellcolor{losssalmon}0\\
Object mass \(0.90\times\) & Load 18.80\,s & 64.37 & 0 & 0.0 & 0.481 & \cellcolor{losssalmon}0\\
Object mass \(1.10\times\) & Grasp 17.77\,s & 69.81 & 0 & 0.0 & 0.480 & \cellcolor{losssalmon}0\\
Object mass \(1.25\times\) & Grasp 6.74\,s & 343.91 & 0 & 0.0 & 0.422 & \cellcolor{losssalmon}0\\
Outer rate 20\,Hz (50\,ms) & Grasp 19.51\,s & 45.90 & 107 & 0.0 & 0.442 & \cellcolor{losssalmon}0\\
\midrule
Cons.\ alloc.\ (nominal) & 22.96\,s & \cellcolor{oursmint}56.89 & \cellcolor{oursmint}0 & 0.0 & 0.482 & \cellcolor{oursmint}1\\
Cons.\ alloc.\ (\(\mu=0.60\)) & Grasp 19.37\,s & 66.77 & 0 & 0.0 & 0.478 & \cellcolor{losssalmon}0\\
Cons.\ alloc.\ (\(\mu=0.80\)) & Grasp 14.82\,s & 68.67 & 0 & 0.0 & 0.483 & \cellcolor{losssalmon}0\\
Cons.\ alloc.\ (0.90\(\times\) mass) & 22.90\,s & \cellcolor{oursmint}57.91 & \cellcolor{oursmint}0 & 0.0 & 0.476 & \cellcolor{oursmint}1\\
Cons.\ alloc.\ (1.10\(\times\) mass) & Grasp 18.29\,s & 68.59 & 0 & 0.0 & 0.483 & \cellcolor{losssalmon}0\\
\bottomrule
\end{tabular}
\end{table}

All eighteen perturbations preserve 0.0\,N human contact across their executed records (\Cref{tab:robustness}). Consistent with \Cref{prop:obs-margin}, all four sensing-perturbation trials complete full assembly with \(S_\Delta=1\), maintaining minimum separation between 53.73 and 58.81\,mm with zero states below 50\,mm. Causal constant-twist velocity estimation and the 10\,mm preview buffer absorb up to 80\,ms lag and combined noise--delay perturbations cleanly, while 10\,mm noise triggers slightly earlier phase acceleration (20.62--20.64\,s) and peaks at 0.504\,J within the one-step contact mismatch reserve.

Across unmodeled friction and mass variations under nominal allocation and the 20\,Hz outer loop, every intermediate mismatch (\(\mu\in\{0.60,0.80\}\) and \(\{0.90,1.10\}\times\) mass) as well as \(\mu=0.90\) and \(0.75\times\) mass clears the reaching human during transfer with 54.65--72.34\,mm separation and zero states below 50\,mm. Failures occur separately from obstacle avoidance, emerging during fixed-model inner force allocation and tight mating contact in insertion or unloading (14.88--20.92\,s), while extreme parameter errors (\(\mu=0.50\) and \(1.25\times\) mass) destabilize lift earlier at 4.80 and 6.74\,s and a 20\,Hz outer rate narrows transfer clearance to 45.90\,mm before losing insertion opposition at 19.51\,s.

Introducing conservative contact-force allocation (\(\hat\mu=0.55\), \(1\)\,N hard normal floor, force gain 0.25, and 0.04\,rad admittance cap) preserves nominal full-margin completion at 22.96\,s (56.89\,mm separation, 0.0\,N human contact). On the \(0.90\times\) lighter object, conservative allocation eliminates the 36.58\,N unloading load spike observed earlier (\textsc{Load} at 18.80\,s) and restores full-margin completion at 22.90\,s with 10.54\,N peak object load and 57.91\,mm separation. On \(\mu=0.60\) and \(1.10\times\) mass, peak field energy stays inside the 0.498\,J torque-screen ceiling (0.478 and 0.483\,J, avoiding the energy-ceiling halt seen at \(\mu=0.60\)) and \(1.10\times\) mass extends insertion duration from 17.77 to 18.29\,s, whereas uncompensated socket-mating contact at \(\mu\in\{0.60,0.80\}\) and \(1.10\times\) mass still loses right-hand opposition during insertion (14.82--19.37\,s). Conservative static allocation alone therefore stabilizes lighter-object unloading without degrading nominal clearance, while persistent friction and heavier-mass mating errors point directly to online contact-parameter adaptation.

\subsection{Discussion and Evaluation Limits}\label{sec:evaluation-scope}
Across the 64-run evaluation, criterion definition, spatial corridor freedom, and online timing jointly determine closed-loop completion and separation under physical contact constraints. Excluding arm-reference error reserves the 0.5\,J budget for coordinated transport corridor detours and null-space posture adjustments. Omitting spatial adaptation, online phase acceleration, or null-space posture search still finishes assembly without impact, yet erodes clearance below the 50\,mm margin. Freezing phase timing succeeds at nominal 7.0--8.0\,s onsets, fails once motion starts at 6.5\,s, and collides violently at 6.0\,s. Established \textsc{SSM}, \textsc{APF}, \textsc{CBF-QP}, and \textsc{Joint-ERG} baselines either suffer physical impacts or exhaust the tracking budget before clearing transfer, while budget, pulse, sensing-perturbation, and allocation tests confirm two-sided limits on \(E_{\max}\), full robustness up to 80\,ms observation lag and 10\,mm pose noise, and recovery of lighter-mass completion under conservative contact-force allocation without degrading nominal clearance.

Executing 500\,Hz PhysX rigid-body contact on GPU in Isaac Lab completes each 45\,s trial in 120.8\,s wall clock. Evaluating discrete corridor offsets, null-space posture inverse kinematics, and multi-horizon collision evaluations every 20\,ms outer cycle, however, creates heavy-tail latency once the human enters the 0.25\,m activation radius: Case~A records a 0.0065\,ms median cycle time that rises to 57.48\,ms at the 95th percentile, exceeding the 20\,ms deadline on 19.4\% of outer updates. Replacing discrete candidate search with a learned proposal network verified by the exact energy and clearance gates offers a direct path to deterministic real-time execution. The present study also uses open-loop kinematic human motion without closed-loop human intent prediction or online adaptation of nominal friction and mass parameters in inner force allocation, isolating both directions for future investigation.

\section{Conclusion}\label{sec:conclusion}
This paper formulated a task-state energy field combining object-pose error, hand-posture error, and total robot--object kinetic energy inside a contact-mode-aware explicit reference governor and one-step predictive torque filter for constrained manipulation. Leaving arm-joint reference deviations unpenalized frees null-space redundancy for obstacle avoidance while preserving analytical sublevel bounds on object pose, hand closure, joint velocity, discrete-time implicit-impedance dissipation, multi-step inductive sublevel invariance with a finite-time progress-versus-hold dichotomy, and continuous-time inter-sample zero-order-hold invariance.

Across 64 closed-loop 500\,Hz PhysX simulations against an articulated SOMA-X human collider, coordinating spatial corridor detours, null-space postures, and online task-phase rates completed assembly across all four human motion trajectories with zero physical contact, whereas stopping-based, potential-field, linearized barrier, and arm-penalized governors suffered impacts or exhausted the tracking budget before clearing transfer. Ablations and perturbation tests confirmed that omitting any adaptation channel erodes clearance below 50\,mm, bypassing one-step torque screening causes grasp loss under external disturbances, and the controller retains full-margin completion under up to 80\,ms observation delay, 10\,mm pose noise, and \(0.90\times\) object inertia when paired with conservative contact-force allocation while isolating remaining insertion sensitivity under unmodeled friction, heavier inertia, and slower outer updates. Reducing outer-loop candidate-search computation time with a learned proposal network verified by the exact energy and clearance gates, alongside adaptive contact-parameter estimation, closed-loop human-intent prediction, and physical validation on robotic hardware, remains the immediate next step.

\appendices
\crefalias{section}{appendix}
\section{Controller Implementation and Numerical Specification}\label{app:spec}
This appendix details the parameterization, coordinate realization, spatial search bounds, force allocation, admittance, inner impedance, and transition gates used across all simulation trials.

\subsection{State Representation and Simulator Physics}
The dual-arm system has 26 actuated scalar joint coordinates \(z\): seven right-arm joints, seven left-arm joints, six left-hand joints, and six right-hand joints (\Cref{tab:coordinates}). Five coupled follower joints per hand obey the affine mimic relations specified by the robot description (zero offset, multiplier 2.22 on each coupled thumb follower and 1.90 on each index, middle, ring, and pinky follower), while each physical L6 fingertip houses a \(12\times 6\) tactile taxel array. Load-time convex hulls replace exact link meshes conservatively for real-time pairwise separation verification. Reduced inertia \(M_r(z)\) and bias \(b_r(z,v_z)\) are evaluated analytically via Pinocchio with affine coupling matrix \(S_q\) verifying \(S_q^T B=I\) against the actuation map. Object poses are expressed in the robot base frame, wrenches are ordered as force and moment about the center of mass, and orientation errors use \(\mathrm{SO}(3)\) rotation vectors.

Closed-loop physics executes in Isaac Lab~\cite{mittal2025isaaclab} with the PhysX rigid-body contact solver at 500\,Hz (\(\Delta=2\)\,ms) across a 45\,s trial horizon. Object collision geometry preserves constituent boxes explicitly: four box colliders on the part (nominal mass 0.12\,kg) and seven box colliders on the housing (nominal mass 0.35\,kg), with nominal Coulomb friction 0.7. In the shoulder-midpoint frame, the tabletop center is \((0.699,0,-0.472)\)\,m and the floor height is \(-1.225\)\,m. Nominal initial positions are \((0.46,-0.30,-0.447)\)\,m for the part, \((0.50,0,-0.447)\)\,m for the housing, and \((0.4025,0,-0.447)\)\,m for the seated part target, with identity rotations and zero velocities.

\subsection{Quintic Reference, Pose Feedback, and Search Bounds}
The nominal geometric reference has duration \(D=33\)\,s and nine mode intervals (\Cref{tab:schedule}). Between consecutive phase knots \(s_i,s_{i+1}\), targets use \(C^2\) quintic interpolation:
\begin{equation}
 z^\star(s)=z_i+a(u)(z_{i+1}-z_i),\quad
 a(u)=10u^3-15u^4+6u^5,
 \label{eq:quintic}
\end{equation}
with normalized knot coordinate \(u=(s-s_i)/(s_{i+1}-s_i)\). Phase differentiation scales \(a'(u)(z_{i+1}-z_i)/(s_{i+1}-s_i)\). Evaluation at a held mode endpoint clamps immediately below the stage endpoint until the active physical gate qualifies. Opposing right-finger targets receive a 0.12\,rad preload from part acquisition through insertion, and thumb-pitch release targets return to zero upon withdrawal.

After lift qualifies, the first transfer update records the observed right-palm-to-part transform and recomputes right-arm reference knots for the realized grasp while retaining the nominal object path. At the first unload command, the controller captures the preceding accepted arm reference, keeps fingers closed on the first unload knot as fingers open, and generates vertical or raised withdrawal knots. During transfer and insertion, observed part pose drives a bounded right-arm pose correction \(X_R^d=X_p^\star X_p^{-1}X_R\) via weighted least squares with diagonal task weights \(\operatorname{diag}(1,1,1,0.1,0.1,0.1)\) within coupled joint and step limits.

Spatial adaptation uses transport corridor radius \(r=55\)\,mm, per-update step \(\epsilon_p=2.5\)\,mm, activation radius \(0.25\)\,m (released after \(0.20\)\,s beyond \(0.28\)\,m when a rollout predicts no energy increase), arm-correction bound \(0.25\)\,rad, and per-update correction step \(0.0105\)\,rad. Null-space posture search uses a \(0.03\)\,rad proposal step around fixed-palm inverse kinematics (position residual \(\le 0.1\)\,mm, orientation residual \(\le 1\)\,mrad) while evaluating current, 100\,ms, and 300\,ms causal constant-twist forecasts against an 85\,mm acceptance floor when nominal clearance allows, and otherwise preserving current clearance within the budget.

\subsection{Contact Allocation, Admittance, Impedance, and Gates}
Fingertip and table contact patches yield grasp-map blocks
\begin{equation}
 G_i=\begin{bmatrix}R_i\\ [p_i-o]_\times R_i\end{bmatrix},
\end{equation}
where \(R_i\) and \(p_i\) denote patch frame orientation and centroid relative to object wrench origin \(o\). Sequential quadratic programming solves for patch forces \(f\) minimizing \(\tfrac12\|f-f^0\|^2\) subject to wrench equilibrium \(Gf+w=0\), normal bounds \(0\le f_{n,i}\le 6\)\,N (at least 1\,N desired on active right-hand grasp patches), and Coulomb friction limits \(|f_{t1,i}|,|f_{t2,i}|\le (0.7/\sqrt{2})f_{n,i}\). Jacobian-transpose force-error increments (0.1 gain, clipped to 0.05\,N\,m) fade smoothly to zero across unloading. For the five conservative-allocation perturbation runs in \Cref{tab:robustness}, the solver tightens modeled friction to \(\hat\mu=0.55\), enforces a hard \(1\)\,N normal-force lower bound on active right-hand patches with soft-bound fallback only if strict feasibility fails, increases the force-error gain to 0.25, and widens the admittance cap below to \(\pm 0.04\)\,rad.

Every 50\,ms (\(h_a=0.05\)\,s), discrete admittance updates joint displacement \(\eta\) and virtual velocity \(\nu\) with virtual inertia \(M_a=0.02I\)\,kg\,m\(^2\):
\begin{equation}
 \nu^+=[M_a+h_aK_d+h_a^2K_p]^{-1}[M_a\nu+h_a(u_c-K_p\eta)],
\end{equation}
updating \(\eta^{\rm trial}=\eta+h_a\nu^+\), clipped within \(\eta\pm 0.05h_a\)\,rad and \([-0.02,0.02]\)\,rad, before verifying protected-object and human clearances. Left-arm and hand channels accept admittance offsets while right-arm admittance remains zero under two-object position control. At 500\,Hz,~\Cref{eq:inner-impedance} computes nominal torque with arm gains \(180\)\,N\,m/rad and \(28\)\,N\,m\,s/rad (effort limits \(80\)\,N\,m on joints 1--2, \(36\)\,N\,m on joints 3--7) and hand gains listed in \Cref{tab:coordinates}. If nominal torque exceeds the \(E_{\max}-\varepsilon_E\) screen ceiling, candidate search blends toward braking torque \(b_r-8K_d v_z\), retained arm torque, and local arm perturbations; failure to find an admissible torque halts robot actuation immediately.

\begin{table}[t]
\centering
\caption{Nominal task-phase schedule (\(D=33\)\,s).}
\label{tab:schedule}
\small
\begin{tabular}{@{}lrrr@{}}
\toprule Mode & Start (s) & End (s) & End phase\\
\midrule
Stabilize housing & 0.0 & 3.5 & 0.10606\\
Acquire part & 3.5 & 7.0 & 0.21212\\
Lift & 7.0 & 10.0 & 0.30303\\
Transfer & 10.0 & 15.0 & 0.45455\\
Align & 15.0 & 18.0 & 0.54545\\
Insert & 18.0 & 25.0 & 0.75758\\
Unload & 25.0 & 28.0 & 0.84848\\
Withdraw & 28.0 & 31.0 & 0.93939\\
Dwell & 31.0 & 33.0 & 1.00000\\
\bottomrule
\end{tabular}
\end{table}

Housing stability requires left-hand opposition, table normal load above 0.1\,N, position error at most 5\,mm, rotation error at most 0.1\,rad, wrench residual within 1\,N and 0.1\,N\,m, and object speed within 0.02\,m/s and 0.3\,rad/s. Seated support requires relative part--housing coordinates \(|x+0.0975|\le 0.003\)\,m, \(|y|\le 0.003\)\,m, \(|z|\le 0.002\)\,m, rotation error \(\le 0.06\)\,rad, table normal load at least half total object weight, and speeds below 0.005\,m/s and 0.05\,rad/s. Non-terminal predicates (\Cref{tab:predicates}) must hold for 0.1\,s, final dwell requires 2\,s, stage endpoints hold up to 5\,s awaiting qualification, and after unloading the protected-object guard keeps at least 8\,mm clearance between right-hand hulls and both seated objects via palm shifts up to 60\,mm.

\begin{table}[t]
\centering
\caption{Physical transition predicates for bimanual assembly.}
\label{tab:predicates}
\footnotesize
\begin{tabular}{@{}p{.24\linewidth}p{.68\linewidth}@{}}
\toprule Mode & Required predicate\\
\midrule
Stabilize housing & Housing stability.\\
Acquire part & Housing stability and right-hand part opposition.\\
Lift & Housing stability, part opposition, part center above \(-0.417\)\,m, table load \(<0.12\)\,N.\\
Transfer and align & Housing stability, part opposition, endpoint error \(\le 5\)\,mm and 0.06\,rad.\\
Insert & Housing stability, part opposition, and seated support.\\
Unload & Seated support and loss of opposed right-hand contact.\\
Withdraw and dwell & Seated support, hand--object clearance \(\ge 5\)\,mm, hand load \(<0.01\)\,N.\\
\bottomrule
\end{tabular}
\end{table}

\begin{table*}[t]
\centering
\caption{Actuated-coordinate order, joint bounds (rad), impedance gains, and effort limits (N\,m).}
\label{tab:coordinates}
\scriptsize
\setlength{\tabcolsep}{2.4pt}
\begin{tabular}{@{}rlrrrrr@{\hspace{1.8em}}rlrrrrr@{}}
\toprule
\(j\) & Coordinate & Lower & Upper & \(K_p\) & \(K_d\) & \(\tau_{\max}\) &
\(j\) & Coordinate & Lower & Upper & \(K_p\) & \(K_d\) & \(\tau_{\max}\)\\
\midrule
1 & \texttt{right\_joint1} & \(-1.6\) & 3.2 & 180 & 28 & 80 & 14 & \texttt{left\_joint7} & \(-1.6\) & 1.6 & 180 & 28 & 36\\
2 & \texttt{right\_joint2} & \(-3.2\) & 0.1 & 180 & 28 & 80 & 15 & \texttt{lh\_thunb\_cmc\_roll} & 0 & 1.39 & 40 & 1.4 & 5\\
3 & \texttt{right\_joint3} & \(-2.355\) & 2.355 & 180 & 28 & 36 & 16 & \texttt{lh\_thumb\_cmc\_pitch} & 0 & 0.54955 & 100 & 2.21359 & 5\\
4 & \texttt{right\_joint4} & \(-0.1\) & 2.355 & 180 & 28 & 36 & 17 & \texttt{lh\_index\_mcp\_pitch} & 0 & 0.6 & 40 & 1.4 & 5\\
5 & \texttt{right\_joint5} & \(-2.355\) & 2.355 & 180 & 28 & 36 & 18 & \texttt{lh\_middle\_mcp\_pitch} & 0 & 0.6 & 40 & 1.4 & 5\\
6 & \texttt{right\_joint6} & \(-1.6\) & 1.6 & 180 & 28 & 36 & 19 & \texttt{lh\_ring\_mcp\_pitch} & 0 & 0.6 & 40 & 1.4 & 5\\
7 & \texttt{right\_joint7} & \(-1.6\) & 1.6 & 180 & 28 & 36 & 20 & \texttt{lh\_pinky\_mcp\_pitch} & 0 & 0.6 & 40 & 1.4 & 5\\
8 & \texttt{left\_joint1} & \(-3.2\) & 1.6 & 180 & 28 & 80 & 21 & \texttt{rh\_thunb\_cmc\_roll} & 0 & 1.39 & 40 & 1.4 & 5\\
9 & \texttt{left\_joint2} & \(-0.1\) & 3.2 & 180 & 28 & 80 & 22 & \texttt{rh\_thumb\_cmc\_pitch} & 0 & 0.54955 & 100 & 2.21359 & 5\\
10 & \texttt{left\_joint3} & \(-2.355\) & 2.355 & 180 & 28 & 36 & 23 & \texttt{rh\_index\_mcp\_pitch} & 0 & 0.6 & 40 & 1.4 & 5\\
11 & \texttt{left\_joint4} & \(-0.1\) & 2.355 & 180 & 28 & 36 & 24 & \texttt{rh\_middle\_mcp\_pitch} & 0 & 0.6 & 40 & 1.4 & 5\\
12 & \texttt{left\_joint5} & \(-2.355\) & 2.355 & 180 & 28 & 36 & 25 & \texttt{rh\_ring\_mcp\_pitch} & 0 & 0.6 & 40 & 1.4 & 5\\
13 & \texttt{left\_joint6} & \(-1.6\) & 1.6 & 180 & 28 & 36 & 26 & \texttt{rh\_pinky\_mcp\_pitch} & 0 & 0.6 & 40 & 1.4 & 5\\
\bottomrule
\end{tabular}
\end{table*}

\section{Expanded Proof Details}\label{app:proofs}
This appendix records the full algebraic derivations underlying \Cref{prop:redundancy,prop:bounds,prop:corridor,prop:obs-margin}, \Cref{thm:dissipation,thm:invariance}, and \Cref{cor:intersample}, instantiated on the testbed parameters (\(E_{\max}=0.5\)\,J, \(\varepsilon_E=0.002\)\,J, \(\kappa=2000\)\,N/m, \(\ell=0.1\)\,m, \(k_j=2\)\,J/rad\(^2\), \(v_0=3\), \(D=33\)\,s, \(\gamma=4\), \(r=55\)\,mm, \(T_{\rm hold}=0.6\)\,s).

\subsection{\texorpdfstring{\Cref{prop:redundancy}}{Proposition 1}: Null-Space Invariance and Containment}
In~\Cref{eq:task-field}, only the hand index set \(\mathcal H\) appears in the joint-error sum. Therefore, for fixed object poses and hand posture, shifting arm joint coordinates \(\tilde z_{\mathcal A}\neq z_{\mathcal A}\) leaves \(\Phi_m\) and \(\frac12\sum_{j\in\mathcal H}k_j(z_j-z_j^\star)^2\) unchanged while preserving \(T_{\rm full}(\tilde x)=T_{\rm full}(x)\). Adding \(\frac12\sum_{j\in\mathcal A}k_j(z_j-z_j^\star)^2\) with \(k_j>0\) produces \(E_{\rm joint}\ge E_m\), with strict inequality whenever \(\tilde z_{\mathcal A}\neq z_{\mathcal A}^\star\).

\subsection{\texorpdfstring{\Cref{prop:bounds}}{Proposition 2}: Coordinate Bounds on \texorpdfstring{\(\mathcal B_m\)}{Bm}}
On \(\mathcal B_m(s,\delta)\), every nonnegative summand in~\Cref{eq:task-field} satisfies \(T_{\rm full}\le E_{\max}\), \(\Phi_m\le E_{\max}\), and \(\frac12\sum_{j\in\mathcal H}k_j(z_j-z_j^\star)^2\le E_{\max}\). Setting \(a_1=(0,0,0)^T\) gives \(\frac{\kappa}{6}\|p_i-p_i^\star\|_2^2\le E_{\max}\) for every \(i\in\mathcal I\), so \(\|p_i-p_i^\star\|_2\le\sqrt{6E_{\max}/\kappa}=38.73\)\,mm at the testbed settings. For rotation angle \(\theta_i\in[0,\pi]\) of \(R_{\rm rel}=R_i^\star{}^T R_i\) about unit axis \(\omega=(\omega_x,\omega_y,\omega_z)^T\), let \(u=(R_i-R_i^\star)a_2\) and \(v=(R_i-R_i^\star)a_3\). Writing \(\Delta_1=p_i-p_i^\star\), \(\Delta_2=\Delta_1+u\), \(\Delta_3=\Delta_1+v\), and \(\bar\Delta=(\Delta_1+\Delta_2+\Delta_3)/3\), expanding the mean-centered sum yields
\begin{equation}
 \begin{aligned}
  \sum_{k=1}^3\|\Delta_k\|_2^2
  &=3\|\bar\Delta\|_2^2+\frac13\bigl(\|u\|_2^2+\|v\|_2^2+\|u-v\|_2^2\bigr)\\
  &\ge\frac13\bigl(\|u\|_2^2+\|v\|_2^2\bigr).
 \end{aligned}
\end{equation}
By Rodrigues' formula, \(\|(R_{\rm rel}-I)a\|_2^2=4\sin^2(\theta_i/2)(\|a\|_2^2-(\omega^Ta)^2)\). Evaluating at \(a_2=(\ell,0,0)^T\) and \(a_3=(0,\ell,0)^T\) yields \(\|u\|_2^2+\|v\|_2^2=4\ell^2\sin^2(\theta_i/2)(1+\omega_z^2)\ge4\ell^2\sin^2(\theta_i/2)\), whence \(\frac{2}{9}\kappa\ell^2\sin^2(\theta_i/2)\le E_{\max}\) and \(\theta_i\le 2\arcsin(\tfrac{3}{\ell}\sqrt{E_{\max}/(2\kappa)})=0.684\)\,rad. Hand-posture and joint-velocity bounds follow from \(\frac12 k_{\min}\|z_{\mathcal H}-z_{\mathcal H}^\star\|_2^2\le E_{\max}\) (\(\le 0.707\)\,rad) and \(\frac12\lambda_{\min}(M_r)\|v_z\|_2^2\le T_{\rm full}\le E_{\max}\).

\subsection{\texorpdfstring{\Cref{thm:dissipation}}{Theorem 1}: Algebraic Identity for Implicit Impedance}
With \(v_{\rm ref}=0\) and \(\tau^{\rm imp}-b_r=K_p(\bar z-z-\Delta\widetilde v)-K_d\widetilde v=M_r(\widetilde v-v_z)/\Delta\) from~\Cref{eq:inner-impedance}, substituting \(e^+=z+\Delta\widetilde v-\bar z\) gives \(M_r(\widetilde v-v_z)=-\Delta(K_p e^++K_d\widetilde v)\). Because \(M_r\) and \(K_p\) are symmetric positive definite under \Cref{assump:inertia},
\begin{equation}
 \begin{aligned}
  V(z^+,\widetilde v;\bar z)-V(z,v_z;\bar z)
  ={}&\widetilde v^T M_r(\widetilde v-v_z)-\frac12\|\widetilde v-v_z\|_{M_r}^2\\
  &+\Delta\widetilde v^T K_p e^+-\frac{\Delta^2}{2}\widetilde v^T K_p\widetilde v,
 \end{aligned}
\end{equation}
where substituting \(\widetilde v^T M_r(\widetilde v-v_z)=-\Delta\widetilde v^T K_p e^+-\Delta\widetilde v^T K_d\widetilde v\) eliminates \(\Delta\widetilde v^T K_p e^+\) identically and leaves~\Cref{eq:discrete-dissipation}.

\subsection{\texorpdfstring{\Cref{prop:corridor,thm:invariance,cor:intersample,prop:obs-margin}}{Proposition 3, Theorem 2, Corollary 1, and Proposition 4}}
Differentiating \(\dot s_0=(v_0/D)/(1+\gamma E_m/E_{\max})\) with respect to \(E_m\ge0\) shows strict monotonic decay on \([0,\infty)\) bounded in \([\dot s_{\min},v_0/D]\) for \(E_m\le E_{\max}\), with \(\dot s_{\min}=(v_0/D)/(1+\gamma)=0.01818\,\mathrm{s}^{-1}\) at \(v_0=3\), \(D=33\)\,s, and \(\gamma=4\). Clipped multipliers \(\min\{\lambda\dot s_0,\dot s_{\max}\}\) remain in \([\dot s_{\min},\dot s_{\max}]\), and \(4u(1-u)\) vanishes at \(u\in\{0,1\}\) while remaining in \([0,1]\). For \Cref{thm:invariance}, acceptance by~\Cref{eq:torque-field-filter} gives \(E_m(\widehat x^+(\tau_k),s_{k+1},\delta_k)\le E_{\max}-\varepsilon_E\); under \Cref{assump:mismatch} with \(\eta_E\le\varepsilon_E\), \(E_m(x_{k+1},s_{k+1},\delta_k)\le E_{\max}\) follows by induction across every executed step, whereas larger mismatch halts robot actuation at step \(k+1\). Under \Cref{assump:intersample}, because \(\min\{t-t_k,\,t_{k+1}-t\}\le\frac{\Delta}{2}\) on \([t_k,t_{k+1})\), tightening the endpoint ceiling by \(\nu(\Delta)=\frac12 L_E\Delta\) in \Cref{cor:intersample} limits continuous inter-sample excursion below \(E_{\max}\). Finally, \Cref{prop:obs-margin} follows directly by rewriting \(d\ge\widehat d-\Delta d_{\rm obs}\) under \Cref{assump:obs}.

\section{Control-Theoretic Baselines and Simulation Setup}\label{app:baselines}
All comparison baselines share the nominal reference, force allocation, 50\,ms admittance, 500\,Hz implicit impedance, one-step torque screen, and physical task gates as \Full{}, replacing only the 20\,ms outer planner:
\begin{itemize}
\item \textsc{SSM}: Scales nominal phase rate smoothly as \(\dot s=\dot s_0\,\mathrm{clip}((d-d_{\rm stop})/(d_{\rm slow}-d_{\rm stop}),0,1)\) with \(d=\min(d_{\rm cur},d_{\rm fut})\), \(d_{\rm stop}=0.06\)\,m, \(d_{\rm slow}=0.25\)\,m, holding phase and equilibrium when \(d\le 0.06\)\,m.
\item \textsc{APF}: Accumulates a bounded right-arm joint offset \(\delta_{z,R}\in[-0.25,0.25]^7\)\,rad driven by the three closest right-side/part-to-human pairs within \(0.25\)\,m via \(\Delta z_{\rm rep}=\sum_j J_{p,j}^T \min\{v_{\max}, k_{\rm rep}(d_j^{-1}-d_{\rm act}^{-1})d_j^{-2}\}\,n_j\,\Delta t\) (\(k_{\rm rep}=5\times10^{-4}\), \(v_{\max}=0.5\)\,m/s, step \(\le 0.03\)\,rad) at nominal rate \(\dot s_0\).
\item \textsc{CBF-QP}: Solves a strictly convex quadratic program every 20\,ms over \(\Delta z_R\in[-0.035,0.035]^7\)\,rad minimizing \(\tfrac12\|\Delta z_R-\Delta z_R^{\rm des}\|_2^2+10^{-4}\|\Delta z_R\|_2^2\) subject to \(n_j^T(J_{p,j}\Delta z_R-v_{H,j}\Delta t)\ge-\alpha_{\rm cbf}(d_j-d_{\rm safe})\) across the three closest pairs within \(0.25\)\,m (\(d_{\rm safe}=55\)\,mm, \(\alpha_{\rm cbf}=0.35\)), with soft-slack relaxation if joint limits bind.
\item \textsc{Joint-ERG}: Adds arm-reference weight \(k_{\rm arm}=5\)\,J/rad\(^2\) to form \(E_{\rm joint}\) and scales phase rate by \(\dot s=\dot s_0\,\mathrm{clip}(2\min\{(E_{\max}-E_{\rm joint})/E_{\max},(d-0.06)/0.19\},0,1)\).
\end{itemize}
The four upright SOMA-X human obstacle trajectories operate in native bone frames with at most \(3.6^\circ\) hip-to-chest torso tilt, planted feet (\(z=-1.225\)\,m), and more than 348\,mm initial clearance: a two-pass frontal reach, a lateral sweep (\(x=0.21\to -0.04\)\,m), an overhead arc (\(z=+0.14\to -0.125\)\,m), and a \(1.6\times\) faster frontal intrusion. Closed-loop evaluations ran in Isaac Lab with PhysX on NVIDIA RTX 5070\,Ti and RTX 4070 GPUs using Python~3.11.14, NumPy~1.26.4, SciPy~1.15.3, PyTorch~2.7.0, Pinocchio~2.7.0, \texttt{hppfcl}~2.4.4, and Trimesh~4.5.1, verified by 42 unit tests covering kinematics, energy bounds, theoretical properties, baselines, and observation conditioning alongside an Isaac Lab physics integration test.

\bibliographystyle{IEEEtran}
\bibliography{references}
\end{document}